\pdfoutput=1
\documentclass[10pt,twocolumn]{article}

\usepackage[margin=0.68in,top=0.75in,bottom=0.76in]{geometry}
\usepackage{times}
\usepackage{microtype}
\usepackage{amsmath,amssymb,amsthm}
\usepackage{booktabs}
\usepackage{multirow}
\usepackage{graphicx}
\usepackage[table]{xcolor}
\usepackage{enumitem}
\usepackage{caption}
\usepackage{placeins}
\usepackage[numbers,sort&compress]{natbib}
\usepackage[colorlinks=true,linkcolor=dobotteal,citecolor=dobotblue,urlcolor=dobotblue,pdfauthor={Jingsheng Shi},pdftitle={Dobot Robotics: Lean Vision-Language Flow Matching for Whole-Body Humanoid Loco-Manipulation}]{hyperref}

\setlist[itemize]{leftmargin=1.22em,itemsep=1.7pt,topsep=2.4pt}
\setlist[enumerate]{leftmargin=1.32em,itemsep=1.7pt,topsep=2.4pt}

\newtheorem{proposition}{Proposition}

\newcounter{dobotalg}

\definecolor{dobotblue}{HTML}{1F4E79}
\definecolor{dobotteal}{HTML}{1E6F73}
\definecolor{dobotterra}{HTML}{B85D3B}
\definecolor{dobotgray}{HTML}{4A5568}
\definecolor{dobotrow}{HTML}{ECF5F3}
\definecolor{dobothdr}{HTML}{F3F6F9}

\newcommand{\dobot}{\texorpdfstring{\textup{Dobot Robotics}}{Dobot Robotics}}
\newcommand{\hdojo}{\texorpdfstring{\textup{HumanoidDojo}}{HumanoidDojo}}
\newcommand{\rolljepa}{\texorpdfstring{\textup{Roll-JEPA}}{Roll-JEPA}}

\title{\vspace{-1.4em}\textbf{\dobot: Lean Vision-Language Flow Matching for\\Whole-Body Humanoid Loco-Manipulation}}

\author{Jingsheng Shi \\ Dobot}
\date{}

\begin{document}

\twocolumn[{%
\renewcommand\twocolumn[1][]{#1}%
\maketitle
\vspace{-3.5em}
\begin{center}
  \captionsetup{hypcap=false}
  \includegraphics[width=0.84\textwidth]{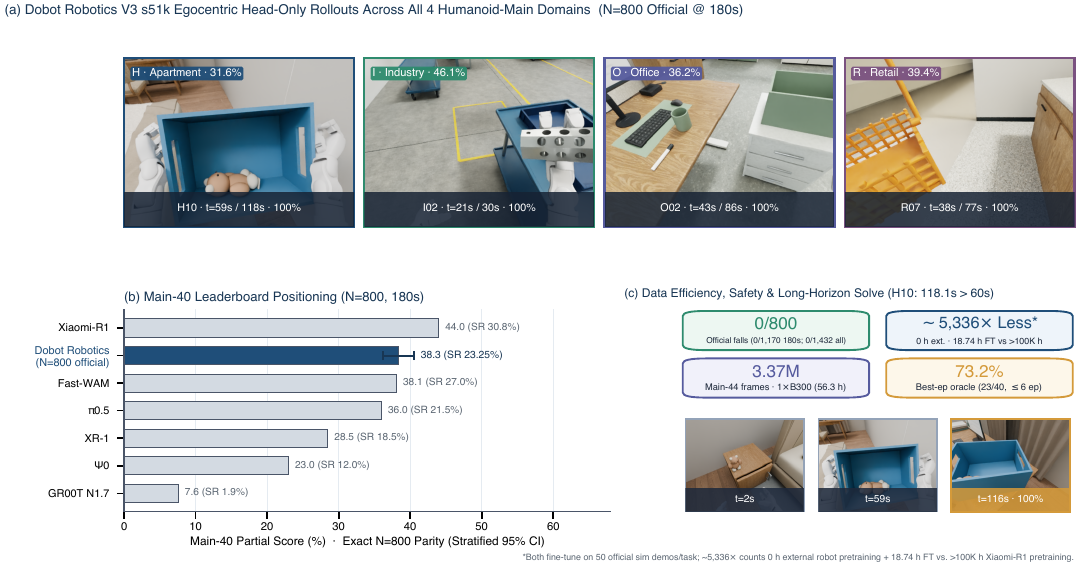}
  \captionof{figure}{\textbf{\dobot\ achieves competitive whole-body humanoid loco-manipulation on \hdojo\ from head-only egocentric RGB with zero external robot-action pretraining (exact $N{=}800$ parity).} (a)~Egocentric 50\,Hz rollouts of \dobot\ V3 (\texttt{s51k}, official $N{=}800$ at 180\,s) across all four \texttt{Humanoid-Main} domains: Apartment (\texttt{H10}, 118\,s, 31.6\% PS), Industry (\texttt{I02}, 30\,s, \textbf{46.1\%}), Office (\texttt{O02}, 86\,s, 36.2\%), and Retail (\texttt{R07}, 77\,s, 39.4\%). (b)~\texttt{Main-40} Partial Score (PS) and Success Rate (SR) at exact $N{=}800$ parity vs.\ official baselines: \dobot\ reaches \textbf{38.34\% PS} (stratified 95\% CI $[36.22, 40.58]$) and \textbf{23.25\% SR} (186/800), exceeding \texttt{Fast-WAM} PS (38.1\%) and surpassing $\pi_{0.5}$ (36.0\% / 21.5\%) on both PS and SR. (c)~Efficiency and safety: \textbf{0/800} official falls (\textbf{0/1,170} unique 180\,s; \textbf{0/1,432} all sweeps incl.\ Wuji-8), \textbf{$\sim$5,336$\times$ fewer robot trajectory hours} than \texttt{Xiaomi-Robotics-1} ($>100{,}000$\,h pretraining; both fine-tune on the same 50 official sim demos/task, measuring 0\,h external + 18.74\,h official \texttt{Main-44} FT), 3.37M frames ($1{\times}$B300, 56.3\,h), 73.23\% best-ep oracle (23/40 solved), and 118.1\,s \texttt{H10} solve.}
  \label{fig:teaser}
\end{center}
\vspace{-0.15em}
}]

\begin{abstract}
Whole-body humanoid loco-manipulation from head-only egocentric RGB requires coordinating bipedal balance, bimanual reaching, and multi-finger contact over 180\,s (50\,Hz) without wrist cameras or privileged poses. Frontier humanoid VLAs often rely on large-scale external robot pretraining (e.g., $>100{,}000$\,h of real trajectories in \texttt{Xiaomi-Robotics-1}) or auxiliary world-model bridges, leaving open how far a single-GPU policy trained with zero external robot pretraining can reach. We present \textbf{\dobot}, a standalone vision-language flow-matching policy initialized solely from general-purpose \texttt{Qwen3.5-4B} (0\,h external robot pretraining) and fine-tuned directly on official \hdojo\ demonstrations (50 demos/task; \texttt{Main-44}: 3,373,512 frames = 18.74\,h, \textbf{$\sim$5,336$\times$} or $\sim$3.7 orders of magnitude fewer robot trajectory hours than $>100{,}000$\,h pretraining; both systems fine-tune on the same 50 official sim demos/task). \dobot\ pairs an adapted hybrid \texttt{Qwen3.5-4B} backbone (unfrozen ViT, language LoRA $r{=}32$, cross-layer RMSNorm fusion, text-before-image ordering) with a 14-layer FP32 OT-CFM Action-Chunk DiT ($d{=}768$, $H{=}32$, 629.9M trainable of 4.84B total). \rolljepa\ ($4{\times}8$ BPTT + dual-end action anchor) and \texttt{ProgressHead} stay strictly training-only (zero inference cost). \texttt{ContactGatedTacEncoder} enforces a hard RMS-pressure deadband guaranteeing bit-exact $0.0$ zero-contact drift alongside \texttt{WujiDex20SynergyHead}. At deployment, $K{=}4$ geometric-medoid 8-step Heun ODE sampling, a calibrated SONIC slew limit ($r{=}4.2\,\mathrm{s}^{-1}$), and a strict-past ring buffer stabilize control. On the complete official \texttt{Main-40} 800-episode protocol ($40{\times}20$ at 180\,s, strict scoring), one frozen checkpoint (\texttt{V3 s51k}, 56.3\,h on $1{\times}$B300) reaches \textbf{38.34\% PS} (stratified 95\% CI $[36.22, 40.58]$; valid-only 38.68\%) and \textbf{23.25\% SR} (186/800, $[20.88, 25.62]$), exceeding \texttt{Fast-WAM} PS (38.1\%) and surpassing $\pi_{0.5}$ (36.0\% / 21.5\%) on both PS and SR, leading Industry at \textbf{46.12\%}, scoring $>0\%$ on all 40/40 tasks (26/40 solved), and recording \textbf{0/800 official falls} (\textbf{0/1,170} unique 180\,s; \textbf{0/1,432} total). On five-finger \texttt{Wuji-8} (\texttt{Tac-4}), \dobot\ reaches \textbf{30.44\% PS / 25.0\% SR} (\texttt{S03} at 100\%, $0.00$\,pp tactile drop). Six ablations show mono-bridge pruning wins all 14 metrics ($-17.5\%$ latency, $-15.7\%$ VRAM, $-7.4\%$ MSE), 32.3\% of official solves finish past 60\,s, medoid $K{=}4$ beats $K{=}1$/$8$, 50/50 soups collapse ($-10.52$\,pp) via bilinear LoRA cross-terms, and square-root reweighting lowers offline L1 yet drops closed-loop PS ($-5.27$\,pp). Code and receipts are Apache-2.0.
\end{abstract}

\section{Introduction}
\label{sec:intro}

Whole-body humanoid loco-manipulation combines two historically separate control challenges: maintaining dynamic bipedal stability while navigating cluttered indoor environments, and executing multi-stage bimanual or five-finger contact interactions from egocentric vision alone. The \hdojo\ benchmark~\citep{guo2026humanoiddojo,humanoiddojo2026leaderboard} standardizes this problem on a 29-DoF Unitree G1 humanoid simulated in MuJoCo~\citep{todorov2012mujoco} and controlled at 50\,Hz through the 64-D SONIC whole-body motion interface~\citep{luo2026sonic}, paired with either dual 7-DoF Dex3-1 hands (\texttt{Main-40}, 78-D actions across Apartment, Industry, Office, and Retail) or dual 20-DoF Wuji five-finger hands with optional tactile arrays (\texttt{Dex-4} and \texttt{Tac-4}, 104-D actions). Policies observe only a single head-mounted $480{\times}640$ RGB stream and proprioception over episodes lasting up to 180\,s (9,000 control ticks), scored by deterministic kinematic phase completion.

Existing systems evaluated on \hdojo\ span monolithic vision-language-action (VLA) models (\texttt{Xiaomi-\allowbreak Robotics-1}~\citep{xiaomi2026robotics1}, $\pi_{0.5}$~\citep{pi2025pi05}, \texttt{XR-1}~\citep{fan2026xr1}, $\Psi_0$~\citep{wei2026psi0}, \texttt{GR00T~\allowbreak N1.7}~\citep{nvidia2025groot,nvidia2026groot17}), world-action models (\texttt{Fast-WAM}~\citep{yuan2026fastwam}), and agentic IK+WBC pipelines (\texttt{GPT-6-Astra}~\citep{humanoiddojo2026leaderboard}) (Table~\ref{tab:positioning}). Several central scientific questions remain open in this design space. First, how much of frontier humanoid VLA capability requires large-scale external robot-action pretraining (such as $>100{,}000$\,h of real-world trajectories in \texttt{Xiaomi-Robotics-1}), versus starting from a general-purpose vision-language model (0\,h external robot pretraining) and fine-tuning a lean flow-matching stack directly on the official 50 simulation demonstrations per task (18.74\,h on \texttt{Main-44}, $\sim$5,336$\times$ fewer robot trajectory hours)? Second, do auxiliary test-time world-model bridges improve manipulation, or does removing them before training yield both faster inference and lower action error? Third, across 40 heterogeneous tasks spanning a $13.61{\times}$ demonstration-length skew, how sensitive are closed-loop evaluations to horizon truncation, action slew calibration, test-time flow sampling, weight averaging, and task-length reweighting? Fourth, why do published baselines lose up to 25.6\,pp on five-finger \texttt{Tac} tasks when tactile maps are enabled, and can an architectural invariant eliminate zero-contact tactile drift altogether?

\begin{table*}[t]
  \centering
  \footnotesize
  \setlength{\tabcolsep}{2.8pt}
  \caption{\textbf{Positioning of \dobot\ against official \hdojo\ leaderboard baselines~\citep{guo2026humanoiddojo,humanoiddojo2026leaderboard}.} All \texttt{Main-40} entries (including \dobot) are evaluated over the complete official $N{=}800$ protocol ($40{\times}20$ at 180\,s); official \texttt{Tac-4} baselines use $N{=}80$ (Wuji subset \texttt{c2}). \textbf{Fair-comparison scope:} both \dobot\ and leaderboard baselines such as \texttt{Xiaomi-Robotics-1} fine-tune on the same official \hdojo\ simulation demonstrations (50 episodes/task); the $\sim$5,336$\times$ data-efficiency ratio ($\sim$3.73 orders of magnitude) measures zero external robot-action pretraining (0\,h external + 18.74\,h official \texttt{Main-44} FT vs.\ $>100{,}000$\,h real-world pretraining + official FT). $\dagger$ marks partial sample size on \texttt{Wuji-8 V3} ($N{=}4$ official \texttt{Tac-4} runs); full 95\% CIs appear in Table~\ref{tab:main40}.}
  \label{tab:positioning}
  \resizebox{\textwidth}{!}{%
  \begin{tabular}{@{}lccccccc@{}}
    \toprule
    \textbf{System} & \textbf{Family} & \textbf{Action / Interface} & \textbf{Auxiliary Reg.\ / Infer} & \textbf{Ext.\ Robot Pretrain / Setup} & \textbf{Main-40 PS / SR} & \textbf{Wuji Tac-4 PS / SR} & \textbf{0-Contact Drift} \\
    \midrule
    \texttt{Xiaomi-Robotics-1}~\citep{xiaomi2026robotics1} & VLA & SONIC64+hands & None & $>100{,}000$\,h real + official FT & 44.0\% / 30.8\% & 7.1\% / 1.3\% & Unbounded \\
    \texttt{Fast-WAM}~\citep{yuan2026fastwam} & WAM & SONIC64+hands & Video co-train (0 @ infer) & Video WAM + official FT (BS 128) & 38.1\% / 27.0\% & 24.4\% / 20.0\% & Unbounded \\
    $\pi_{0.5}$~\citep{pi2025pi05} & VLA & SONIC64+hands & None & Multi-robot VLA + official FT & 36.0\% / 21.5\% & 41.0\% / 21.3\% & Unbounded \\
    \texttt{XR-1}~\citep{fan2026xr1} & VLA & SONIC64+hands & Unified vision-motion codes & Cross-embodiment + official FT & 28.5\% / 18.5\% & 38.9\% / 20.0\% & Unbounded \\
    $\Psi_0$~\citep{wei2026psi0} & VLA & SONIC64+hands & Ego-video VLM pretrain & Ego-human + robot + official FT & 23.0\% / 12.0\% & 23.2\% / 8.8\% & Unbounded \\
    \texttt{GPT-6-Astra}~\citep{humanoiddojo2026leaderboard} & Agent & IK + WBC & High-level planner & Zero-shot agent & 15.0\% / 4.8\% & --- & N/A \\
    \texttt{GR00T N1.7}~\citep{nvidia2025groot,nvidia2026groot17} & VLA & SONIC64+hands & Dual-system VLM+DiT & Humanoid pretrain + official FT & 7.6\% / 1.9\% & 0.0\% / 0.0\% & Unbounded \\
    \midrule
    \rowcolor{dobotrow}
    \textbf{\dobot\ (Ours)} & \textbf{Lean VLA} & \textbf{SONIC64 + Dex3/Wuji} & \textbf{Roll-JEPA (0 @ infer)} & \textbf{0\,h ext.\ + 18.74\,h FT (1$\times$B300)} & \textbf{38.34\% / 23.25\%} {\scriptsize($N{=}800$)} & \textbf{30.4\% / 25.0\%}$^\dagger$ & \textbf{Exact 0.0 ($L_\infty$)} \\
    \bottomrule
  \end{tabular}}
\end{table*}

We address these questions with \textbf{\dobot}, a lean vision-language flow-matching stack engineered from the ground up for zero-robot-pretraining data efficiency, single-GPU training, exact tactile invariance, and transparent reproducibility. \dobot\ pairs an unfrozen vision tower and LoRA-adapted \texttt{Qwen3.5-4B} backbone~\citep{qwen2026qwen35,yang2025gateddeltanet,hu2022lora} with a 14-layer FP32 OT-CFM Action-Chunk DiT~\citep{lipman2023flowmatching,tong2024otcfm,peebles2023dit}, restricts predictive latent regularization (\rolljepa~\citep{yang2026rolljepa} and \texttt{ProgressHead}) strictly to training time, and stabilizes 50\,Hz deployment via batched $K{=}4$ geometric-medoid Heun ODE selection and calibrated SONIC slew limiting.

\paragraph{Contributions.}
\begin{enumerate}
  \item \textbf{Zero-External-Pretraining Single-GPU Lean Flow-Matching Architecture (Section~\ref{sec:method}):} Starting strictly from general-purpose \texttt{Qwen3.5-4B} (0\,h external robot trajectories), we adapt the hybrid VLM (unfrozen ViT at $0.15{\times}$ LR, LM LoRA $r{=}32$ at $0.35{\times}$ LR, text-before-image causal layout, cross-layer RMSNorm fusion) to drive a 14-layer FP32 OT-CFM DiT ($d{=}768$, $H{=}32$, $R{=}4$ repeated diffusion steps), paired with strictly training-only \rolljepa\ ($4{\times}8$ BPTT + dual-end action anchor) and \texttt{ProgressHead} regularizers (zero inference cost) and single-GPU systems optimizations (\texttt{lm\_only} gradient checkpointing, batched vision SDPA, Triton \texttt{causal\_conv1d}, sparse EMA).
  \item \textbf{Provable Zero-Contact Tactile Invariance and Five-Finger Synergy (Section~\ref{sec:tactile_synergy}, Proposition~\ref{prop:zero_drift}):} We formulate \texttt{ContactGatedTacEncoder} with a hard RMS-pressure deadband and zero-initialized residual projection, proving exact $0.0$ $L_\infty$ drift whenever tactile pressure is absent or sub-threshold (deterministic or seeded stochastic). Paired with \texttt{WujiDex20SynergyHead}, \dobot\ achieves \textbf{30.44\% PS / 25.0\% SR} on five-finger \texttt{Tac-4} (\texttt{S03} sweeping at 100\%) with $0.00$\,pp degradation between \texttt{notac} and \texttt{withtac}.
  \item \textbf{Full Official $N{=}800$ \texttt{Main-40} Evaluation at $\sim$5,336$\times$ Less Robot Data and Zero Falls (Section~\ref{sec:results}):} Trained for 56.3\,h on $1{\times}$B300 over 3,373,512 exact 50\,Hz official frames (18.74\,h on \texttt{Main-44}, 17.42\,h on \texttt{Main-40}; $\sim$5,336$\times$ fewer robot trajectory hours than \texttt{Xiaomi-Robotics-1}'s $>100{,}000$\,h external real-world pretraining, both fine-tuning on the same 50 sim demos/task), one frozen checkpoint (\texttt{V3 s51k}) completes the full official \textbf{800/800} ($40{\times}20$) benchmark at \textbf{38.34\% PS} (stratified 95\% CI $[36.22, 40.58]$; valid-only 38.68\%) and \textbf{23.25\% SR} ($186/800$, $[20.88, 25.62]$), exceeding \texttt{Fast-WAM} PS (38.1\%) and surpassing $\pi_{0.5}$ (36.0\% / 21.5\%) on both PS and SR, leading Industry at \textbf{46.12\%} ($+11.0$\,pp above \texttt{Xiaomi-Robotics-1}), scoring $>0\%$ on all 40/40 tasks (26/40 solved), and recording \textbf{0/800 official falls} (\textbf{0/1,170} unique 180\,s; \textbf{0/1,420} all Main-40; \textbf{0/1,432} incl.\ Wuji-8). We also report the complete $N{=}40\to 800$ convergence curve and separate single-checkpoint performance from two 3-checkpoint diagnostic bounds (\textbf{73.23\%} best episode, 23/40 solved; \textbf{63.21\%} best-of-3 mean, 17/40 solved).
  \item \textbf{Six Controlled Ablations, Negative Findings, and Standalone Apache-2.0 Release (Sections~\ref{sec:ablations}--\ref{sec:limitations}):} We provide verified receipts for auxiliary mono-bridge pruning ($-17.5\%$ latency, $-15.7\%$ VRAM, $-7.4\%$ MSE, plus why hot-unplugging fails), horizon truncation (32.3\% of 186 official solves occur past 60\,s) and SONIC rate calibration ($r{=}3.2 \to 4.2\,\mathrm{s}^{-1}$), medoid $K{\in}\{1,4,8\}$, linear Model Soup collapse ($-10.52$\,pp) explained by bilinear LoRA algebra, and offline-vs-closed-loop divergence under square-root length reweighting (\texttt{V3.5}). Code, configs, tests, and the full 800-episode audit archive are released under Apache-2.0.
\end{enumerate}

\section{Related Work}
\label{sec:related}

\paragraph{Vision-Language-Action and Flow/Diffusion Robot Policies.}
Action chunking with transformers (ACT)~\citep{zhao2023act} and Diffusion Policy~\citep{chi2024diffusionpolicy} established receding-horizon multimodal action generation for bimanual manipulation, later scaled across embodiments by Octo~\citep{octo2024octo}, OpenVLA~\citep{kim2024openvla}, and RDT-1B~\citep{liu2025rdt1b}. Coupling pretrained vision-language backbones with continuous-time flow matching~\citep{lipman2023flowmatching,tong2024otcfm} and AdaLN-Zero Diffusion Transformers (DiT)~\citep{peebles2023dit}, exemplified by $\pi_0$~\citep{black2025pi0}, $\pi_{0.5}$~\citep{pi2025pi05}, and GR00T N1~\citep{nvidia2025groot}, enabled dexterous continuous control without action discretization error. \dobot\ builds directly on this VLM+OT-CFM lineage, adopting the hybrid GatedDeltaNet and full-attention \texttt{Qwen3.5-4B} backbone~\citep{qwen2026qwen35,yang2025gateddeltanet} (extending the Qwen2.5-VL~\citep{bai2025qwen25vl} and Qwen3~\citep{yang2025qwen3} families) with language-model LoRA~\citep{hu2022lora}, full ViT unfreezing, and an FP32 DiT precision guard trained on a single GPU using LeRobot v2.1 datasets~\citep{cadene2026lerobot}.

\paragraph{Humanoid Whole-Body Loco-Manipulation and \hdojo.}
Scaling humanoid loco-manipulation depends on clean whole-body control abstractions such as SONIC~\citep{luo2026sonic}, which provides a unified 64-D motion-tracking interface over 29-DoF bipedal kinematics. \hdojo~\citep{guo2026humanoiddojo,humanoiddojo2026leaderboard} standardizes long-horizon 180\,s evaluation across 40 \texttt{Main}, 4 \texttt{Dex}, and 4 \texttt{Tac} tasks inside MuJoCo~\citep{todorov2012mujoco}, benchmarking large-scale models including \texttt{Xiaomi-Robotics-1}~\citep{xiaomi2026robotics1} (pretrained on over 100K hours of real trajectories), \texttt{Fast-WAM}~\citep{yuan2026fastwam}, $\pi_{0.5}$~\citep{pi2025pi05}, \texttt{XR-1}~\citep{fan2026xr1}, $\Psi_0$~\citep{wei2026psi0}, and \texttt{GR00T N1.7}~\citep{nvidia2025groot,nvidia2026groot17}. Whereas these baselines combine extensive external robot or video pretraining corpora (such as $>100{,}000$\,h of real trajectories in \texttt{Xiaomi-Robotics-1}) with official benchmark fine-tuning, \dobot\ isolates the zero-robot-pretraining regime: starting from a general-purpose VLM (0\,h external robot data), it trains on strictly the official 50-demo/task \hdojo\ demonstrations (18.74\,h on \texttt{Main-44}, $\sim$5,336$\times$ fewer robot trajectory hours than $>100{,}000$\,h pretraining) on a single GPU.

\paragraph{Predictive Auxiliary Objectives and World-Model Pruning.}
Joint-Embedding Predictive Architectures (I-JEPA~\citep{assran2023ijepa}, V-JEPA~\citep{bardes2024vjepa}, and V-JEPA~2~\citep{assran2025vjepa2}) learn dynamics-aware visual representations in latent space without pixel reconstruction. In robotic control, \texttt{Fast-WAM}~\citep{yuan2026fastwam} retains video co-training during optimization while removing iterative test-time video generation, and \rolljepa~\citep{yang2026rolljepa} regularizes visual encoders via factorized multi-step latent rollout paired with dual-end action anchoring and no EMA target encoder. \dobot\ integrates \rolljepa\ as a zero-inference-cost vision regularizer and presents controlled A/B evidence that pruning an auxiliary test-time mono-bridge residual improves both accuracy and speed.

\paragraph{Tactile Manipulation, Test-Time Selection, and Weight Averaging.}
Visual-tactile and force-aware policies such as Reactive Diffusion Policy~\citep{xue2025rdp} and FoAR~\citep{he2025foar} demonstrate the value of high-rate contact feedback during grasp and insertion phases, while highlighting the risk of non-contact sensor noise corrupting approach motions. \dobot's \texttt{ContactGatedTacEncoder} solves non-contact perturbation by construction via a hard RMS-pressure deadband. At test time, our $K$-candidate $\ell_1$ geometric medoid draws on multivariate $L_1$-median robustness~\citep{vardi2000median} while staying strictly on the learned action manifold. Finally, while weight averaging across fine-tuned checkpoints (SWA~\citep{izmailov2018swa} and Model Soups~\citep{wortsman2022modelsoups}) succeeds inside shared linear mode connectivity basins~\citep{frankle2020lmc}, our negative Model Soup experiment demonstrates how bilinear LoRA cross-terms break parameter interpolation on late humanoid VLA checkpoints.

\section{Method: The \dobot\ Architecture}
\label{sec:method}

\begin{figure*}[t]
  \centering
  \includegraphics[width=0.98\textwidth]{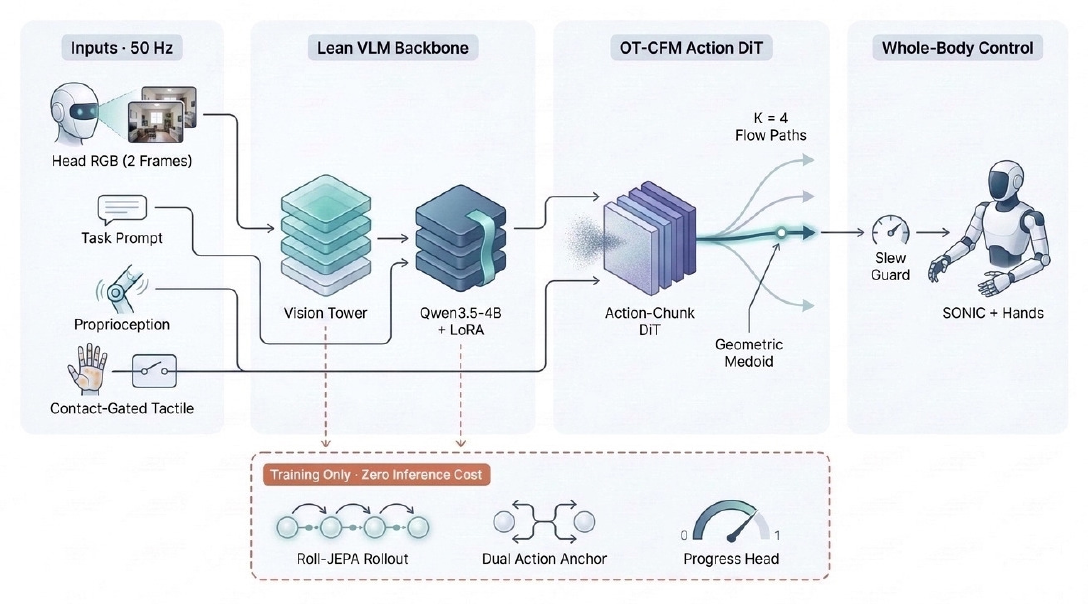}
  \caption{\textbf{Overview of the \dobot\ lean vision-language flow-matching architecture.} \emph{Inputs (50\,Hz):} two temporal head-only RGB frames (\texttt{obs\_stride=10}) enter the unfrozen Vision Tower and natural-language task prompts enter the LoRA-adapted \texttt{Qwen3.5-4B} backbone (text-before-image ordering), while proprioception and the contact-gated tactile encoder bypass the VLM directly into multimodal conditioning. \emph{OT-CFM Action DiT:} a 14-layer FP32 Action-Chunk DiT ($d{=}768$, $H{=}32$; 10-layer $d{=}512$ with \texttt{WujiDex20SynergyHead} for five-finger control) samples $K{=}4$ candidate flow paths via 8-step Heun ODE integration and selects the $\ell_1$ geometric medoid on the executed prefix. \emph{Whole-Body Control:} a causal SONIC slew guard ($r{=}4.2\,\mathrm{s}^{-1}$) produces 50\,Hz \texttt{SONIC + Hands} commands. \emph{Training Only (Zero Inference Cost):} dashed branches attach \rolljepa\ ($4{\times}8$ latent rollout with dual-end action anchor) and \texttt{ProgressHead} exclusively during training; exact module dimensions and parameter counts (4.84B total / 629.9M trainable on \texttt{Main-44 V3}) are detailed in Section~\ref{sec:method} and Table~\ref{tab:params}.}
  \label{fig:arch}
\end{figure*}

\dobot\ is a standalone, single-stack vision-language-action (VLA) policy designed for 50\,Hz whole-body humanoid loco-manipulation under head-only egocentric RGB sensing. Rather than coupling policy execution to an auxiliary pixel or video world model at test time, \dobot\ concentrates all inference capacity into a lean multimodal backbone and a continuous-time Optimal Transport Conditional Flow Matching (OT-CFM) Diffusion Transformer (DiT), while isolating representation regularizers strictly to training (Figure~\ref{fig:arch}).

\subsection{Observation, Action, and Normalization Contracts}
\label{sec:contracts}

At control tick $t$ (50\,Hz, $\Delta t = 0.02$\,s), \dobot\ consumes a temporal stack of $T_{\mathrm{obs}} = 2$ head-camera RGB frames $I_{t-\Delta_{\mathrm{obs}}}, I_t \in \{0,\dots,255\}^{480\times 640\times 3}$ spaced by $\Delta_{\mathrm{obs}} = 10$ ticks ($0.20$\,s), a corresponding proprioceptive history $s_{t-\Delta_{\mathrm{obs}}}, s_t \in \mathbb{R}^{d_s}$, a natural-language task instruction $\ell$, a discrete suite identifier $u \in \{0,1,2,3\}$ (\texttt{Main}, \texttt{Dex}, \texttt{Tac}, \texttt{Real}), and optional bimanual tactile maps $M_t, M_{t-1}$. No wrist cameras, depth sensors, object poses, or task identifiers are used.

\paragraph{Embodiment Action and State Spaces.}
\dobot\ supports two humanoid end-effector spaces over the shared 64-D SONIC whole-body motion interface~\citep{luo2026sonic} (\texttt{[0:29]} 29-DoF target posture, \texttt{[29:35]} root linear/angular velocity, height, and torso orientation, \texttt{[35:64]} 29-D SONIC tracking latents):
\begin{itemize}
  \item \textbf{Dex3-1 (\texttt{Main} and \texttt{Tac/gripper}):} State dimension $d_s = 46$ ($29$ Unitree G1 body joints, $14$ dual Dex3-1 hand joints in official state order \texttt{[index\_0..1, middle\_0..1, thumb\_0..2]} per hand, and $3$-D projected root gravity). Action chunk dimension $d_a = 78$ (\texttt{sonic64+hands14}), with 14-D hand targets ordered in official wire layout \texttt{[thumb\_0..2, index\_0..1, middle\_0..1]} per hand.
  \item \textbf{Wuji Five-Finger (\texttt{Dex} and \texttt{Tac/five-finger}):} State dimension $d_s = 72$ ($29$ G1 body joints, $20$ left and $20$ right five-finger joints, and $3$-D gravity). Action chunk dimension $d_a = 104$ (\texttt{sonic64+wuji40}), with 5 fingers $\times$ 4 DoF (abduction, MCP, PIP, DIP) per hand.
\end{itemize}
Both state and action channels are normalized elementwise using dataset-wide 1st and 99th quantiles (\texttt{quantile\_pm1}):
\begin{equation}
  \tilde{x}_j = 2\,\frac{x_j - q_{0.01,j}}{\max(q_{0.99,j} - q_{0.01,j},\, \epsilon)} - 1,
  \label{eq:qnorm}
\end{equation}
falling back to unit span whenever $q_{0.99,j} - q_{0.01,j} \le \epsilon = 10^{-6}$, with exact affine inversion at inference followed by physical safety clamping to $[a_{\min} - 0.15,\, a_{\max} + 0.15] \cap [-2.5, 2.5]$.

\subsection{Lean Vision-Language Backbone and Multimodal Fusion}
\label{sec:vlm_backbone}

We instantiate the multimodal encoder with \texttt{Qwen3.5-4B}~\citep{qwen2026qwen35}, a hybrid GatedDeltaNet linear-attention~\citep{yang2025gateddeltanet} and full-attention vision-language model ($d_{\mathrm{vlm}} = 2560$, patch size $p = 16$, spatial merge $m = 2$, temporal patch duplication $t_p = 2$).

\paragraph{GPU-Native Patchification and Causal Text-First Layout.}
At evaluation, incoming $480{\times}640$ frames are resized to $240{\times}320$ and patchified on GPU with antialiased bicubic interpolation to $(H_v, W_v) = (288, 384)$ (snapped to multiples of $p \cdot m = 32$), normalized with $\mu = \sigma = (0.5, 0.5, 0.5)$, duplicated across $t_p = 2$, and permuted into $18 \times 24$ patches that merge into $9 \times 12 = 108$ visual tokens per frame. Placing tokenized natural-language instructions ahead of visual tokens (\texttt{text\_before\_images}) ensures that every visual patch attends to the full instruction under causal language-model masking.

\paragraph{Selective Adaptation and Cross-Layer Fusion.}
Frozen pretrained vision encoders often under-resolve fine contact geometry such as finger-handle clearance and thin object edges. We therefore unfreeze the entire vision tower (\texttt{.visual.*}) at a conservative $0.15\times$ learning-rate multiplier while keeping all language-model base weights frozen in BF16 and adapting them through LoRA~\citep{hu2022lora} ($r = 32$, $\alpha = 64$, dropout $0.05$, $0.35\times$ LR) on full-attention projections (\texttt{q/k/v/o\_proj}), GatedDeltaNet projections (\texttt{in\_proj\_qkv}, \texttt{in\_proj\_z}, \texttt{out\_proj}), and MLP projections (\texttt{gate/up/down\_proj}), strictly excluding \texttt{.visual.*} from LoRA wrapping. To retain spatial precision alongside high-level semantics while skipping the vocabulary head, we fuse intermediate layer $h_{\mathrm{mid}}$ (layer 16) with the final hidden state $h_{\mathrm{final}}$ via independent RMSNorm layers and a 2-layer LayerNorm-GELU projection:
\begin{equation}
  \begin{aligned}
  \mathbf{H}_{\mathrm{vlm}} &= \mathrm{MLP}_{\mathrm{fuse}}\!\Big(\big[\mathrm{RMSNorm}(h_{\mathrm{mid}}); \\
  &\qquad\qquad\qquad \mathrm{RMSNorm}(h_{\mathrm{final}})\big]\Big) \in \mathbb{R}^{L \times d},
  \end{aligned}
  \label{eq:vlm_fuse}
\end{equation}
where $d = 768$ (\texttt{Main-44}) or $d = 512$ (\texttt{Wuji-8}). Masked mean pooling over non-padded tokens followed by a 2-layer SiLU projection yields the global visual-language summary $\mathbf{g}_{\mathrm{vlm}} \in \mathbb{R}^d$.

\paragraph{Proprioceptive Velocity and Conditioning Sequence.}
From the normalized state history, we compute finite-difference velocity $\Delta s_t = s_t - s_{t-\Delta_{\mathrm{obs}}}$ (zero-filled when $T_{\mathrm{obs}}=1$, with Gaussian state jitter $\sigma_s = 0.004$ and $5\%$ velocity dropout during training) and encode $[s_t; \Delta s_t] \in \mathbb{R}^{2 d_s}$ through a 2-layer LayerNorm-SiLU MLP into $p_t \in \mathbb{R}^d$. A linear-LayerNorm expander maps $p_t$ into $N_p = 4$ proprioception tokens $P_{\mathrm{prop}} \in \mathbb{R}^{4 \times d}$ so cross-attention in the action DiT can attend separately to posture, root balance, and hand aperture cues. Concatenating $\mathbf{H}_{\mathrm{vlm}}$, a visual motion token $\tau_{\mathrm{vis}}$, suite embedding $e_{\mathrm{suite}}$, proprioception tokens $P_{\mathrm{prop}}$ (optionally modulated by the tactile residual), and (in Wuji mode) a projected synergy anchor token forms the conditioning sequence $\mathbf{c}_{\mathrm{tok}}$ alongside the fused global conditioning vector $\mathbf{g} \in \mathbb{R}^d$.

\paragraph{Systems Throughput Optimizations.}
Training a 4.84B-parameter hybrid VLM with an unfrozen vision tower on a single GPU relies on four systems-level safeguards built directly into the standalone stack: (1)~selective \texttt{lm\_only} gradient checkpointing, which checkpoints the language layers while leaving the unfrozen ViT uncheckpointed when memory allows; (2)~batched SDPA dispatch over packed \texttt{cu\_seqlens} vision attention blocks, eliminating serial per-chunk CUDA loops; (3)~no-copy PEFT LoRA autocast wrappers that retain FP32 master weights without materializing FP32 activation copies; and (4)~an opt-in pure-Triton \texttt{causal\_conv1d} kernel for Qwen3.5 GatedDeltaNet layers plus sparse VLM checkpointing and EMA tracking that exclude frozen base LM tensors.

\subsection{FP32 OT-CFM Action-Chunk DiT}
\label{sec:dit}

\dobot\ generates continuous 50\,Hz action chunks $A_t \in \mathbb{R}^{H \times d_a}$ ($H = 32$, $0.64$\,s) through a 14-layer AdaLN-Zero Diffusion Transformer~\citep{peebles2023dit} ($d = 768$, 12 heads, MLP ratio $3.0$, SwiGLU feed-forward blocks; 10 layers, $d = 512$, 8 heads for \texttt{Wuji-8}). Each block modulates temporal chunk self-attention, conditioning cross-attention over $(\mathbf{H}_{\mathrm{vlm}}, \mathbf{c}_{\mathrm{tok}})$, and SwiGLU feed-forward updates from the combined time and global context embedding $\mathbf{c} = \mathrm{MLP}_t(\phi_{\mathrm{sin}}(t)) + \mathrm{MLP}_g(\mathbf{g})$, with AdaLN gate biases initialized to $0.1$.

\paragraph{FP32 Precision Guard.}
While the 4B VLM runs under BF16 autocast, BF16 dynamic range can cause overflow or quantization drift inside deep AdaLN-modulated SwiGLU blocks during continuous ODE integration. Wrapping \texttt{predict\_velocity} in an explicit FP32 guard (\texttt{dit\_fp32=True}) casts conditioning tensors and ODE states to FP32 at negligible latency overhead while stabilizing both training and 8-step Heun integration.

\paragraph{Optimal Transport Conditional Flow Matching Objective.}
Given a normalized ground-truth action chunk $\mathbf{x}_1 \in \mathbb{R}^{H \times d_a}$ and Gaussian noise $\mathbf{x}_0 \sim \mathcal{N}(0, I)$, OT-CFM~\citep{lipman2023flowmatching,tong2024otcfm} constructs the straight linear displacement path
\begin{equation}
  \mathbf{x}_t = (1 - t)\,\mathbf{x}_0 + t\,\mathbf{x}_1, \qquad \mathbf{u}_t = \mathbf{x}_1 - \mathbf{x}_0,
  \label{eq:otcfm_path}
\end{equation}
and regresses the conditional velocity field $v_\theta(\mathbf{x}_t, t \mid \mathbf{c}_{\mathrm{tok}}, \mathbf{g})$ toward $\mathbf{u}_t$. Following $\pi_0$~\citep{black2025pi0}, flow time $t$ is drawn from a noise-weighted Beta distribution (\texttt{beta\_pi0}): $u \sim \mathrm{Beta}(1.5, 1.0)$, $t = \mathrm{clip}(1 - (0.999\,u + 0.001), \epsilon, 1-\epsilon)$, concentrating gradient budget on high-noise regions where trajectory mode selection occurs. To amortize the VLM forward pass, each cached conditioning tuple $(\mathbf{c}_{\mathrm{tok}}, \mathbf{g})$ is reused across $R = 4$ independent $(\mathbf{x}_0, t)$ draws per optimization step. The weighted velocity objective is:
\begin{equation}
  \begin{aligned}
  \mathcal{L}_{\mathrm{CFM}} &= \frac{1}{d_a \sum_{h=0}^{H-1} w_h m_h} \sum_{h=0}^{H-1} w_h m_h \\
  &\quad \times \sum_{j=1}^{d_a} \lambda_j \big(v_\theta(\mathbf{x}_t, t \mid \mathbf{c}_{\mathrm{tok}}, \mathbf{g})_{h,j} - u_{t,h,j}\big)^2,
  \end{aligned}
  \label{eq:cfm_loss}
\end{equation}
where $w_h \propto \exp(-\eta h)$ ($\eta = 0.03$, mean-normalized to 1) prioritizes near-horizon execution accuracy, $m_h \in \{1.0, 0.20\}$ down-weights episode-end padded steps, and $\lambda_j = 1.5$ for hand channels ($j > 64$) versus $1.0$ for SONIC64 whole-body channels ($j \le 64$).

\subsection{Training-Only Auxiliary Heads: \rolljepa\ and \texttt{ProgressHead}}
\label{sec:aux_heads}

To regularize the unfrozen vision tower and multimodal representation against action-prediction shortcuts without adding any inference cost, \dobot\ attaches two strictly training-only auxiliary heads.

\paragraph{Factorized \rolljepa\ Latent Rollout and Dual-End Action Anchor.}
Adapting \rolljepa~\citep{yang2026rolljepa} to 50\,Hz humanoid control, let $h = n \cdot k = 4 \times 8 = 32$ steps ($0.64$\,s) denote the rollout horizon. When the vision tower is unfrozen, both the current visual embedding $z_t \in \mathbb{R}^d$ and the future embedding $z_{t+h} \in \mathbb{R}^d$ are computed through a single batched vision-only pass (\texttt{encode\_visual\_only}, invoking zero LLM layers) using the \emph{same} trainable encoder, with \textbf{no EMA target network and no stop-gradient} on $z_{t+h}$. Starting from $z^{(0)} = z_t$, a lightweight recurrent predictor unrolls $n = 4$ residual transitions conditioned on consecutive $k = 8$-step normalized action chunks $a_{ik:(i+1)k}$:
\begin{equation}
  \begin{aligned}
  z^{(i+1)} &= z^{(i)} + f_{\mathrm{pred}}\!\Big(\big[z^{(i)};\; W_a\, a_{t+ik:t+(i+1)k}\big]\Big), \\
  &\qquad i = 0,\dots,n-1,
  \end{aligned}
  \label{eq:rolljepa_step}
\end{equation}
producing $\hat{z}_{t+h} = z^{(n)}$. To prevent representational collapse without variance-covariance regularizers (VICReg/SIGReg), a single shared 3-layer LayerNorm-GELU action anchor MLP $f_{\mathrm{anc}}$ predicts normalized $h$-step action chunks from \emph{both} endpoints $(z_t, s_t)$ and $(z_{t+h}, s_{t+h})$ under masked $\ell_1$ supervision:
\begin{equation}
  \begin{aligned}
  \mathcal{L}_{\mathrm{RJ}} &= \lambda_{\mathrm{feat}}\,\mathbb{E}\!\left[\mathbf{1}_{\mathrm{valid}}\,\frac{1}{d}\|\hat{z}_{t+h} - z_{t+h}\|_2^2\right] \\
  &\quad + \frac{\lambda_{\mathrm{act}}}{2}\Big(\mathcal{L}_1\big(f_{\mathrm{anc}}(z_t, s_t), A_{t:t+h}\big) \\
  &\qquad\qquad + \mathcal{L}_1\big(f_{\mathrm{anc}}(z_{t+h}, s_{t+h}), A_{t+h:t+2h}\big)\Big),
  \end{aligned}
  \label{eq:rolljepa_loss}
\end{equation}
with $\lambda_{\mathrm{feat}} = \lambda_{\mathrm{act}} = 0.25$. Both heads are bypassed during \texttt{predict\_action\_chunk()} and serving, yielding zero inference latency or VRAM overhead.

\paragraph{Normalized Episode Progress Head.}
A 2-layer MLP predicts scalar episode progress $\hat{p}_t = \sigma(\mathrm{MLP}_{\mathrm{prog}}(\mathbf{g})) \in [0, 1]$, supervised against $p_t = \mathrm{frame\_idx} / \max(L_{\mathrm{ep}} - 1, 1)$ via Smooth $\ell_1$ loss ($\beta = 0.05$, weight $\lambda_{\mathrm{prog}} = 0.10$). Like \rolljepa, it is dropped at deployment.

\subsection{Contact-Gated Tactile Encoding and Five-Finger Synergy Head}
\label{sec:tactile_synergy}

A recurring failure mode when attaching tactile encoders to visuomotor policies is \emph{zero-contact drift}: during approach and locomotion phases (when tactile arrays read zero or low-amplitude sensor noise), non-zero MLP biases or layer statistics perturb the conditioning vector and degrade non-tactile policies.

\paragraph{Contact-Gated Tactile Encoder.}
Given bimanual pressure maps $M_t \in [0,1]^{C_h \times H_{\mathrm{tac}} \times W_{\mathrm{tac}}}$ ($3 \times 11$ for Dex3; $24 \times 32$ for Wuji) and first-order temporal slip cue $\Delta M_t = M_t - M_{t-1}$, \texttt{ContactGatedTacEncoder} extracts per-hand RMS pressure norm
\begin{equation}
  \|M_t\|_{\mathrm{RMS}}^{(c)} = \frac{\|M_t^{(c)}\|_F}{\sqrt{H_{\mathrm{tac}} W_{\mathrm{tac}}}}, \qquad c_t = \max_{c \in \{L, R\}} \|M_t\|_{\mathrm{RMS}}^{(c)},
  \label{eq:rms_contact}
\end{equation}
alongside 7 physical descriptors per hand (peak pressure, active area fraction, pressure centroid $(c_x, c_y)$, mean and max $|\Delta M_t|$, and RMS slip energy). A 2-layer convolutional encoder over $[M_t; \Delta M_t]$ concatenated with these 8 descriptors feeds a 32-D bottleneck $z_{\mathrm{tac}}$ (fused across hands via \texttt{bimanual\_fuse}). Output projection $W_{\mathrm{out}}, b_{\mathrm{out}}$ is strictly zero-initialized and gated by a hard deadband at threshold $\tau_c$ ($\tau_c = 0.0018$ on \texttt{Wuji-8}; $0.001$ default):
\begin{equation}
  \begin{aligned}
  g_{\mathrm{tac}}(c_t) &= \mathbf{1}[c_t > \tau_c]\,\sigma\!\big(20\,(c_t - \tau_c)\big), \\
  r_{\mathrm{tac}}(M_t, M_{t-1}) &=
  \begin{cases}
    g_{\mathrm{tac}}(c_t)\,\big(W_{\mathrm{out}} z_{\mathrm{tac}} + b_{\mathrm{out}}\big), & c_t > \tau_c,\\
    \mathbf{0} \in \mathbb{R}^d, & c_t \le \tau_c,
  \end{cases}
  \end{aligned}
  \label{eq:tac_gate}
\end{equation}
evaluated via explicit conditional masking (\texttt{torch.where}) so sub-threshold frames never propagate finite-precision bias or \texttt{NaN} artifacts. During training, tactile modality dropout ($p_{\mathrm{drop}} = 0.50$ on \texttt{Wuji-8}) keeps the visual-proprioceptive pathway self-reliant. The residual $r_{\mathrm{tac}}$ is added to both proprioception tokens ($\gamma_{\mathrm{tac}} \odot r_{\mathrm{tac}}$) and global context $\mathbf{g}$.

\begin{proposition}[Exact Zero-Contact Tactile Drift Invariance]
\label{prop:zero_drift}
Let $\pi_\theta$ denote a \dobot\ policy with arbitrary finite parameters $\theta$ (including after arbitrary gradient updates), contact deadband $\tau_c > 0$, ODE step count $S \ge 1$, solver $\mathcal{S} \in \{\mathrm{Euler}, \mathrm{Heun}\}$, and fixed initial noise draw $\mathbf{x}_0$ (deterministic $\mathbf{x}_0 = \mathbf{0}$ or fixed PRNG seed). For any visual-language-proprioceptive observation $(I_{t-\Delta:t}, s_{t-\Delta:t}, \ell, u)$ and any tactile input $M_t$ satisfying either $M_t = \varnothing$ or $\max_{c \in \{L, R\}} \|M_t^{(c)}\|_F / \sqrt{H_{\mathrm{tac}} W_{\mathrm{tac}}} \le \tau_c$:
\begin{enumerate}
  \item $r_{\mathrm{tac}}(M_t, M_{t-1}) = \mathbf{0} \in \mathbb{R}^d$ bit-exactly in IEEE-754 floating-point arithmetic;
  \item the DiT conditioning inputs satisfy $\mathbf{c}_{\mathrm{tok}}(M_t) = \mathbf{c}_{\mathrm{tok}}(\varnothing)$ and $\mathbf{g}(M_t) = \mathbf{g}(\varnothing)$ bit-identically;
  \item the resulting action chunk satisfies $\|\hat{A}(M_t) - \hat{A}(\varnothing)\|_\infty = 0.0$ exactly.
\end{enumerate}
Moreover, at hot-attach initialization ($W_{\mathrm{out}} = \mathbf{0}, b_{\mathrm{out}} = \mathbf{0}$), $\|\hat{A}(M_t) - \hat{A}(\varnothing)\|_\infty = 0.0$ holds for all $M_t$ regardless of pressure magnitude.
\end{proposition}
Proof is provided in Appendix~\ref{app:proof}.

\paragraph{Wuji 20-DoF Five-Finger Synergy Head.}
For 40-DoF bimanual five-finger control (\texttt{Wuji}), regressing 40 independent joint angles directly from monocular pixels risks anatomically infeasible finger poses. \dobot\ attaches \texttt{WujiDex20SynergyHead} (214.9K parameters), a lightweight synergy projection that maps global context $\mathbf{g}$ to a 14-D grasp-intent vector and mixes $K_{\mathrm{syn}} = 6$ anatomical 20-DoF posture primitives $B_{\mathrm{syn}} \in \mathbb{R}^{6 \times 20}$ (neutral open, cylindrical wrap, precision tripod pinch, lateral key pinch, flat brace, hook carry) plus a bounded residual:
\begin{equation}
  \begin{aligned}
  q_{\mathrm{syn}}^{(h)} &= \mathrm{clip}\!\Big(m_h \odot \big(\mathrm{softmax}(W_s h_h)\, B_{\mathrm{syn}} \\
  &\qquad\quad + 0.25\,\tanh(W_r h_h)\big),\, q_{\mathrm{lo}},\, q_{\mathrm{hi}}\Big),
  \end{aligned}
  \label{eq:wuji_synergy}
\end{equation}
where $m_h \in \{-1, +1\}^{20}$ mirrors abduction joints on the left hand and $[q_{\mathrm{lo}}, q_{\mathrm{hi}}]$ enforces anatomical joint limits. The concatenated 40-D anchor $q_{\mathrm{syn}} = [q_{\mathrm{syn}}^{(L)}; q_{\mathrm{syn}}^{(R)}]$ is projected as an extra conditioning token into the 104-D Wuji DiT and supervised with Smooth $\ell_1$ loss ($\beta = 0.1$, weight $0.25$) against the physical first-step hand action.

\subsection{Closed-Loop Inference: Geometric Medoid Heun ODE, SONIC Rate Calibration, and Ring-Buffer Alignment}
\label{sec:inference}

At deployment, \dobot\ executes receding-horizon chunks at 50\,Hz with chunk stride $P = 10$ ($0.20$\,s between replanning calls, Algorithm~\ref{alg:inference}). Three inference-time mechanisms govern closed-loop stability without modifying trained weights.

\paragraph{Batched $K$-Candidate Geometric Medoid Selection.}
Stochastic flow sampling ($\mathbf{x}_0 \sim \mathcal{N}(0, I)$) captures multimodal manipulation trajectories (e.g., left- vs.\ right-hand reach), whereas deterministic ODE shooting ($\mathbf{x}_0 = \mathbf{0}$) can land in low-density regions between modes. Conversely, averaging $K$ sampled chunks blurs distinct modes into physically invalid intermediate paths. Drawing on multivariate $L_1$-median robustness~\citep{vardi2000median}, \dobot\ runs the VLM encoder \emph{once}, broadcasts conditioning $(\mathbf{c}_{\mathrm{tok}}, \mathbf{g})$ across $K = 4$ independent noise seeds in a single batched FP32 DiT pass ($S = 8$ Heun ODE steps, with Euler on the terminal step), and selects the $\ell_1$ geometric medoid over the executed prefix of length $P = 10$:
\begin{equation}
  \hat{k} = \arg\min_{i \in \{1,\dots,K\}} \sum_{j=1}^{K} \big\| \mathbf{x}_i^{[:10]} - \mathbf{x}_j^{[:10]} \big\|_1.
  \label{eq:medoid}
\end{equation}
Because the medoid is always an actual element of $\{\mathbf{x}_1,\dots,\mathbf{x}_K\}$, it suppresses outlier noise trajectories while staying strictly on the learned action manifold.

\paragraph{SONIC Rate Calibrator.}
To prevent sudden command discontinuities across chunk boundaries without introducing the phase lag of exponential moving average filters, we apply a strictly causal per-tick slew cap to the 64-D SONIC whole-body subspace:
\begin{equation}
  |\Delta s_h| \le r \cdot \Delta t, \qquad s_h \leftarrow \mathrm{clip}\!\big(s_h,\; s_{h-1} - r\,\Delta t,\; s_{h-1} + r\,\Delta t\big),
  \label{eq:rate_cap}
\end{equation}
where $s_h = a_{h, 0:64}$, $\Delta t = 0.02$\,s, and rolling boundary anchor $s_{-1}$ is the final executed step of the previous chunk. Calibrating $r$ from $3.2\,\mathrm{s}^{-1}$ to $4.2\,\mathrm{s}^{-1}$ preserves zero falls while removing upper-body motion attenuation on fast pick-and-place transitions (Section~\ref{sec:ablations}).

\paragraph{Temporal Ring-Buffer Tie-Break Fix.}
When serving $T_{\mathrm{obs}} = 2$ frames with chunk stride $P = 10$ (or $P = 20$ on Wuji) and training stride $\Delta_{\mathrm{obs}} = 10$, naive distance lookup that breaks ties toward newer timestamps can select the current frame twice (\texttt{[t, t]}), collapsing $\Delta s_t = s_t - s_t = \mathbf{0}$. Commit \texttt{a7f8aa9} restricts past-frame lookup strictly to earlier ticks $\mathcal{R}_{<t}$ and breaks equidistant ties toward the older timestamp, guaranteeing distinct temporal pairs (e.g., \texttt{[0,20], [20,40], [40,60]} for $h{=}2, \Delta_{\mathrm{obs}}{=}10, P{=}20$) throughout every episode.

\begin{figure}[t]
  \centering
  \refstepcounter{dobotalg}\label{alg:inference}
  \fbox{\begin{minipage}{0.95\columnwidth}
  \small
  \textbf{Algorithm \thedobotalg: \dobot\ 50\,Hz Closed-Loop Inference}\\[-2pt]
  \rule{\linewidth}{0.4pt}\\[-2pt]
  \textbf{Inputs:} Frozen EMA weights $\theta_{\mathrm{EMA}}$; instruction $\ell$; chunk stride $P{=}10$; $K{=}4$ medoid seeds; $S{=}8$ Heun steps; SONIC slew limit $r{=}4.2\,\mathrm{s}^{-1}$.\\
  1.\ Reset ring buffer $\mathcal{R} \leftarrow \emptyset$, boundary anchor $a_{\mathrm{prev}} \leftarrow \varnothing$, previous tactile map $M_{\mathrm{prev}} \leftarrow \varnothing$.\\
  2.\ \textbf{For} each replanning tick $t = 0, P, 2P, \dots$ \textbf{do}:\\
  3.\ \quad Receive $480{\times}640$ RGB $I_t$ (resized to $240{\times}320$), state $s_t$, and optional $M_t$. Normalize $\tilde{s}_t$ via Eq.~\eqref{eq:qnorm} and append $(t, I_t, \tilde{s}_t)$ to $\mathcal{R}$.\\
  4.\ \quad Select strictly earlier frame $t^- \in \mathcal{R}_{<t}$ minimizing $(|t^- - (t - \Delta_{\mathrm{obs}})|, t^-)$ (or $t$ if $|\mathcal{R}|{=}1$); form temporal stacks $(I_{t^-}, I_t)$ and $(\tilde{s}_{t^-}, \tilde{s}_t)$.\\
  5.\ \quad Encode VLM+proprio+suite+tactile \textbf{once} in BF16 $\to (\mathbf{c}_{\mathrm{tok}}, \mathbf{g})$ via Eqs.~\eqref{eq:vlm_fuse}, \eqref{eq:tac_gate} (\rolljepa\ and \texttt{ProgressHead} skipped).\\
  6.\ \quad Draw $K$ noise chunks $\{\mathbf{x}_0^{(i)}\}_{i=1}^K \sim \mathcal{N}(0, I_{H \times d_a})$ and integrate $S$ Heun ODE steps in FP32 (\texttt{dit\_fp32}) in one batch of size $K$.\\
  7.\ \quad Select $\hat{k}$ via $\ell_1$ geometric medoid on prefix $[:P]$ (Eq.~\eqref{eq:medoid}).\\
  8.\ \quad Invert Eq.~\eqref{eq:qnorm} $\to \hat{A}$, apply SONIC slew cap $r\Delta t$ (Eq.~\eqref{eq:rate_cap}) from $a_{\mathrm{prev}}$, clamp to $[a_{\mathrm{lo}}, a_{\mathrm{hi}}]$.\\
  9.\ \quad Update $a_{\mathrm{prev}} \leftarrow \hat{A}_{P-1}$, $M_{\mathrm{prev}} \leftarrow M_t$, and dispatch $\hat{A}_{0:H}$ over \texttt{AF\_UNIX} IPC.
  \end{minipage}}
\end{figure}

\section{Experimental Setup and Evaluation Protocol}
\label{sec:setup}

\paragraph{Datasets and Exact Frame Statistics.}
All training uses official 50\,Hz \hdojo\ LeRobot v2.1~\citep{cadene2026lerobot} demonstrations (50 episodes per task, no synthetic augmentation episodes, no external private robot data):
\begin{itemize}
  \item \textbf{\texttt{Main-44} (\texttt{dex3\_sim}):} 44 tasks totaling \textbf{2,200 episodes} and \textbf{3,373,512 exact 50\,Hz frames} (\textbf{18.74\,h}; \texttt{Main-40}: 3,134,766 frames = \textbf{17.42\,h} across 10 Apartment \texttt{H}, 10 Industry \texttt{I}, 10 Office \texttt{O}, and 10 Retail \texttt{R} tasks; \texttt{Tac/gripper}: 238,746 frames across 4 tasks). Zero external robot-action pretraining trajectories are used (0\,h external vs.\ $>100{,}000$\,h real-world robot pretraining in \texttt{Xiaomi-Robotics-1}, a $\sim$5,336$\times$ or $\sim$3.73-order-of-magnitude reduction on \texttt{Main-44} and $>5{,}742\times$ on \texttt{Main-40}; both systems fine-tune on the same official 50 sim demos/task). Episode-level stratified train/val splitting yields 3,234,384 training windows and 34,814 held-out validation windows. Across the 40 Main tasks, per-task frame totals span \textbf{23,279} (\texttt{R01}, mean 9.3\,s/ep) to \textbf{316,912} (\texttt{I09}, mean 126.8\,s/ep), a \textbf{13.61$\times$} length skew (median 64,722 frames; full breakdown in Appendix~\ref{app:length_skew}).
  \item \textbf{\texttt{Wuji-8} (\texttt{wuji\_all}):} 8 five-finger tasks totaling \textbf{400 episodes} and \textbf{463,236 exact 50\,Hz frames} (2.57\,h; 231,618 frames in \texttt{Dex/five-finger-notac} + 231,618 frames in \texttt{Tac/five-finger}), split into 445,178 training windows and 4,520 validation windows.
\end{itemize}

\paragraph{Compute Budget and Training Runs.}
\begin{itemize}
  \item \textbf{\texttt{Main-44 V3} (Primary):} Trained for 51,000 steps in \textbf{56.32\,h} (202,756\,s, average 24.2\,samp/s, median instantaneous 25.2\,samp/s) on \textbf{1$\times$ NVIDIA B300 SXM6 AC} (183\,GiB logged VRAM footprint, batch 16 $\times$ grad accum 2 = effective 32, \texttt{task\_balance\_power=0.0} uniform per task, cosine LR $10^{-4} \to 5.5{\times}10^{-6}$, EMA decay $0.999$, 4,835.62M total / 629,866,267 trainable parameters).
  \item \textbf{\texttt{Main-44 V3.5} (Consolidation Ablation):} Warm-started from \texttt{V3 s51k} EMA weights with square-root length-aware task sampling (\texttt{task\_balance\_power=0.5}, LR $3{\times}10^{-5}$, EMA $0.9995$, $1\times$B300); checkpoint \texttt{s5000} (12.1\,h) evaluated across all 40 tasks.
  \item \textbf{\texttt{Wuji-8 V3} (Five-Finger + Tactile):} Trained for 32,000 steps in \textbf{23.24\,h} (83,665\,s) via 6-GPU DDP with $\tau_c = 0.0018$ and $p_{\mathrm{drop}} = 0.50$ (4,681.47M total / 475,714,949 trainable parameters, 10-layer $d{=}512$ DiT).
\end{itemize}

\paragraph{Official Evaluation Protocol and Statistical Reporting.}
All closed-loop rollouts execute inside the unmodified \hdojo\ simulation runtime~\citep{guo2026humanoiddojo,humanoiddojo2026leaderboard} (MuJoCo 3.3.1~\citep{todorov2012mujoco} at 500\,Hz internal / 50\,Hz control on \texttt{Main}, 1000\,Hz internal on \texttt{Dex}/\texttt{Tac}; Isaac Sim 5.1 PathTracing on \texttt{Main} and RaytracedLighting on \texttt{Dex}/\texttt{Tac}; 2.0\,s settle window; 180\,s official episode horizon) over held-out frozen randomized initial states. Official Progress Score computes weighted kinematic phase completion:
\begin{equation}
  \mathrm{PS} = \frac{\sum_i s_i\,(d_i k_i)}{\sum_i d_i k_i} \times 100,
  \label{eq:ps}
\end{equation}
and Success Rate (SR) measures the fraction of episodes achieving $\mathrm{PS} = 100\%$. We enforce \textbf{strict scoring} throughout: retried infrastructure \texttt{ERROR} attempts are deduplicated identically to the official harness, and any \texttt{REVIEW}-flagged episode is scored strictly as $0.0$ (with valid-only scores reported alongside for transparency). For all \dobot\ evaluations, we report exact 95\% Wilson score confidence intervals~\citep{wilson1927probable} for SR and 10,000-resample nonparametric bootstrap 95\% CIs~\citep{efron1979bootstrap} (fixed seed \texttt{20261228}) for PS and paired task-level checkpoint differences.

\paragraph{Complete Official 800-Episode Protocol and Execution Audit.}
Our primary frozen checkpoint (\texttt{V3 s51k + med4\_ode8 + r=4.2}, SHA-256 \texttt{eaad65bf...}) completes the full official \hdojo\ \texttt{Main-40} evaluation protocol: \textbf{40 tasks $\times$ 20 episodes = 800 judged episodes} at 180\,s (exact micro = macro parity with every official leaderboard baseline). Across 852 total cluster attempts, 52 infrastructure retries were skipped per official protocol (46 upstream recorder \texttt{ValueError} exceptions, 5 Isaac Sim renderer \texttt{EOFError} disconnects, and 1 worker process exit; \textbf{zero policy crashes}). Among the 800 judged episodes, 7 \texttt{REVIEW} episodes (2 \texttt{H}, 4 \texttt{I}, 1 \texttt{O}) are scored strictly as $0.0$ (valid-only $n{=}793$ is reported alongside). All numbers are cross-verified between the archived audit summary (\texttt{reports/\allowbreak main40\_800ep\_summary.json}) and raw per-episode \texttt{result.json} receipts to $0.00$\,pp rounded discrepancy, reporting both task-stratified 95\% bootstrap CIs and episode-level 95\% CIs (plus exact Wilson CIs for SR).

\section{Main Experimental Results}
\label{sec:results}

\subsection{\texttt{Main-40} Whole-Body Loco-Manipulation}
\label{sec:main40_results}

\begin{figure*}[t]
  \centering
  \includegraphics[width=\textwidth]{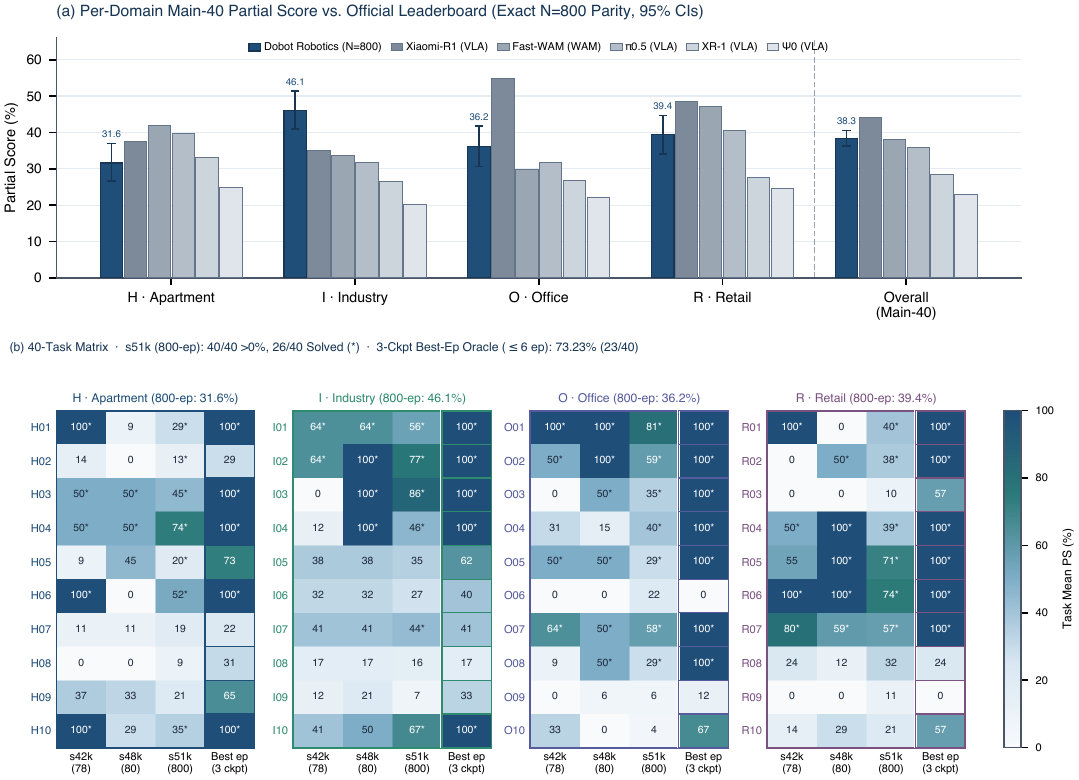}
  \caption{\textbf{\texttt{Main-40} per-domain comparison and complete 40-task matrix (exact $N{=}800$ parity).} (a)~Per-domain PS (\texttt{H}, \texttt{I}, \texttt{O}, \texttt{R}, and Overall with 95\% CIs on \dobot) comparing \dobot\ \texttt{V3 s51k} ($N{=}800$, 200 eps/domain) against official $N{=}800$ leaderboard baselines. \dobot\ leads Industry (\texttt{I}) across all published baselines at \textbf{46.1\%} ($+11.0$\,pp over \texttt{Xiaomi-Robotics-1} 35.1\% and $+12.3$\,pp over \texttt{Fast-WAM} 33.8\%). (b)~Complete 40-task heatmap showing 2-episode checkpoint means for \texttt{s42k} (78) and \texttt{s48k} (80), full 20-episode official means for \texttt{s51k} (800; 40/40 tasks $>0\%$, 26/40 solved marked $^*$), and the diagnostic \emph{Best ep (3 ckpt)} column (max single episode across $\le 6$ baseline rollouts/task: 73.23\% PS, 23/40 solved; max of the 3 checkpoint means is 63.21\% PS, 17/40 at 100\%).}
  \label{fig:main40}
\end{figure*}

Table~\ref{tab:main40} and Figure~\ref{fig:main40} summarize closed-loop \texttt{Main-40} performance for our completed official $N{=}800$ evaluation alongside official $N{=}800$ leaderboard baselines, our $40{\times}2$ late-checkpoint scaling trajectory, and cross-checkpoint diagnostic oracles (complete 40-task matrix in Appendix Table~\ref{tab:task40_full}). Four empirical findings emerge:

\begin{table*}[t]
  \centering
  \footnotesize
  \setlength{\tabcolsep}{2.8pt}
  \caption{\textbf{\texttt{Main-40} whole-body humanoid loco-manipulation results (180\,s official horizon, strict scoring: \texttt{REVIEW=0}, \texttt{ERROR} deduplicated).} All official leaderboard baselines and \dobot\ \texttt{V3 s51k} (official $40{\times}20$) are evaluated over the complete $N{=}800$ protocol (200 episodes per domain; micro = macro)~\citep{humanoiddojo2026leaderboard}. For \dobot\ $N{=}800$, brackets report task-stratified 95\% bootstrap CIs (episode-level 95\% CIs: PS $[35.68, 41.05]$, SR $[20.38, 26.12]$, exact Wilson SR $[20.45, 26.30]$; valid-only $n{=}793$: 38.68\% PS / 23.46\% SR with 7 \texttt{REVIEW} scored 0.0).}
  \label{tab:main40}
  \resizebox{\textwidth}{!}{%
  \begin{tabular}{@{}lccccccccc@{}}
    \toprule
    \textbf{Model / Checkpoint} & \textbf{Eps ($n$)} & \textbf{Overall PS (\%)} & \textbf{95\% CI (PS)} & \textbf{Overall SR (\%)} & \textbf{H (Apt.)} & \textbf{I (Ind.)} & \textbf{O (Off.)} & \textbf{R (Ret.)} & \textbf{Falls} \\
    \midrule
    \texttt{Xiaomi-Robotics-1}~\citep{xiaomi2026robotics1} ($>100$K\,h pretrain) & 800 & 44.00 & --- & 30.80 & 37.60 & 35.10 & \textbf{54.90} & \textbf{48.40} & --- \\
    \rowcolor{dobotrow}
    \textbf{\dobot\ \texttt{V3 s51k} (official $40{\times}20$)} & \textbf{800} & \textbf{38.34} & \textbf{[36.22, 40.58]} & \textbf{23.25} {\scriptsize[20.9, 25.6]} & 31.64 & \textbf{46.12} & 36.22 & 39.37 & \textbf{0} \\
    \texttt{Fast-WAM}~\citep{yuan2026fastwam} & 800 & 38.10 & --- & 27.00 & \textbf{41.90} & 33.80 & 29.70 & 47.20 & --- \\
    $\pi_{0.5}$~\citep{pi2025pi05} & 800 & 36.00 & --- & 21.50 & 39.80 & 31.70 & 31.70 & 40.60 & --- \\
    \texttt{XR-1}~\citep{fan2026xr1} & 800 & 28.50 & --- & 18.50 & 33.10 & 26.60 & 26.80 & 27.60 & --- \\
    $\Psi_0$~\citep{wei2026psi0} & 800 & 23.00 & --- & 12.00 & 24.90 & 20.10 & 22.20 & 24.70 & --- \\
    \texttt{GPT-6-Astra}~\citep{humanoiddojo2026leaderboard} & 800 & 15.00 & --- & 4.80 & 23.90 & 17.00 & 3.10 & 15.90 & --- \\
    \texttt{GR00T N1.7}~\citep{nvidia2025groot,nvidia2026groot17} & 800 & 7.60 & --- & 1.90 & 1.80 & 11.80 & 6.20 & 10.70 & --- \\
    \midrule
    \dobot\ \texttt{V3 s42k} (\texttt{med4}, $r{=}4.2$, $40{\times}2$)$^\ast$ & 78 & 39.82 & [31.07, 49.21] & 26.92 {\scriptsize[18.3, 37.7]} & \textbf{49.58} & 32.16 & 35.52 & 42.28 & \textbf{0} \\
    \dobot\ \texttt{V3 s48k} (\texttt{med4}, $r{=}4.2$, $40{\times}2$) & 80 & 41.49 & [32.33, 51.16] & \textbf{31.25} {\scriptsize[22.2, 42.1]} & 22.69 & \textbf{56.22} & 42.13 & 44.90 & \textbf{0} \\
    \dobot\ \texttt{V3 s51k} (selection baseline, $40{\times}2$) & 80 & 43.52 & [34.68, 52.69] & 28.75 {\scriptsize[20.0, 39.5]} & 37.79 & 51.01 & 50.78 & 34.48 & \textbf{0} \\
    \midrule
    \emph{Best-of-3 Ckpt-Mean Oracle (\texttt{s42k/48k/51k})} & \emph{3 ckpts} & \emph{63.21} & --- & \emph{42.50 (17/40 at 100\%)} & --- & --- & --- & --- & \emph{0} \\
    \emph{Best-Episode Oracle (\texttt{s42k/48k/51k}, $\le 6$ ep/task)} & \emph{3 ckpts} & \emph{73.23} & --- & \emph{57.50 (23/40 solved)} & \emph{71.97} & \emph{69.34} & \emph{77.84} & \emph{73.78} & \emph{0} \\
    \bottomrule
  \end{tabular}}
  \\[2pt]
  \raggedright\scriptsize $^\ast$\texttt{V3 s42k} had 78 non-error episodes (3 \texttt{REVIEW} scored 0.0; valid-only $n{=}75$: 41.41\% PS / 28.00\% SR; counting 2 un-retried \texttt{O09} error slots as 0 gives 38.82\% over $n{=}80$). \texttt{V3 s48k} ep1 ($n{=}40$) reached 44.06\% PS / 35.00\% SR; full $n{=}80$ is reported for fairness. On official $N{=}800$, \texttt{outcome\_SR} is 24.38\% (195/800); domain 95\% CIs: \texttt{H} $[26.56, 36.94]$, \texttt{I} $[40.95, 51.31]$, \texttt{O} $[30.66, 41.84]$, \texttt{R} $[34.05, 44.68]$.
\end{table*}

\begin{figure*}[t]
  \centering
  \includegraphics[width=\textwidth]{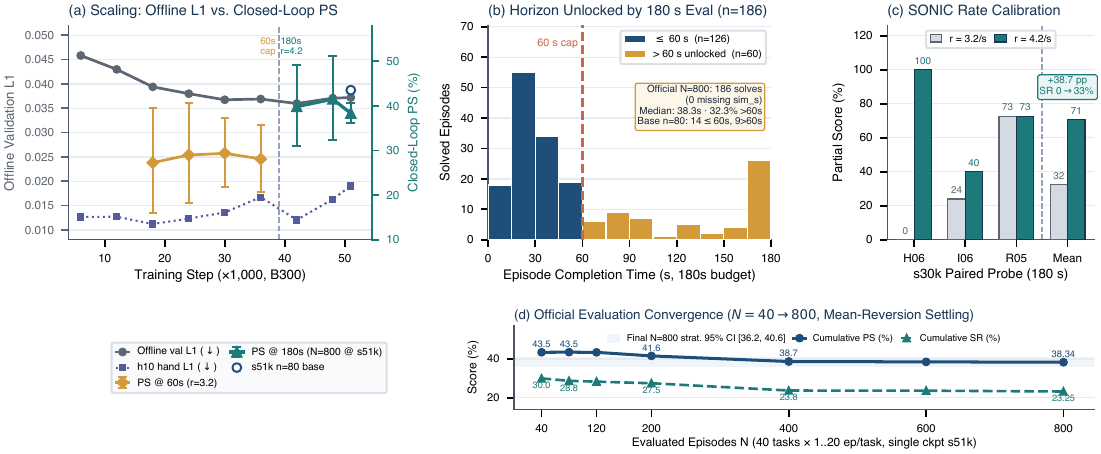}
  \caption{\textbf{Training scaling, 180\,s horizon unlock, SONIC rate calibration, and $N{=}40\to 800$ convergence.} (a)~Offline validation L1 and near-horizon \texttt{h10\_hand} L1 (left axis) vs.\ closed-loop \texttt{Main-40} PS under 60\,s ($r{=}3.2$) and 180\,s ($r{=}4.2$) evaluation (right axis; \texttt{s51k} shows final $N{=}800$ stratified 95\% CI and hollow $n{=}80$ baseline marker). (b)~Completion-time histogram of all \textbf{186} official solves ($N{=}800$, 0 missing \texttt{sim\_s}, min 5.92\,s, median 38.27\,s, mean 63.65\,s): \textbf{32.3\%} (60/186; 23 in 60--120\,s and 37 in 120--180\,s; and 9/23 = 39.1\% on $n{=}80$) complete strictly past 60\,s, explaining the 60\,s plateau. (c)~Paired 3-task probe (\texttt{s30k}, 180\,s): relaxing $r$ from $3.2$ to $4.2\,\mathrm{s}^{-1}$ lifts mean PS from 32.2\% to \textbf{70.9\%} ($+38.7$\,pp; SR $0\% \to 33.3\%$, 0 falls). (d)~Official evaluation convergence of frozen \texttt{V3 s51k} across $N{=}40, 80, 120, 200, 400, 600, 800$ episodes, settling cleanly within the final stratified 95\% CI $[36.2, 40.6]$ past $N{=}400$ (final 38.34\% PS / 23.25\% SR).}
  \label{fig:scaling}
\end{figure*}

\begin{enumerate}
  \item \textbf{Zero-Robot-Pretraining Data Efficiency at Exact $N{=}800$ Parity:} Completing the full official 800-episode benchmark ($40{\times}20$ at 180\,s, 186/800 solves, 546/800 nonzero episodes), a single frozen checkpoint (\dobot\ \texttt{V3 s51k}) achieves \textbf{38.34\% PS} (stratified 95\% CI $[36.22, 40.58]$, episode CI $[35.68, 41.05]$; valid-only $n{=}793$: 38.68\%) and \textbf{23.25\% SR} (stratified CI $[20.88, 25.62]$, Wilson CI $[20.45, 26.30]$; valid-only 23.46\%). At exact $N{=}800$ parity, \dobot\ exceeds official $\#2$ \texttt{Fast-WAM} in PS (38.10\%, while noting \texttt{Fast-WAM} attains 27.00\% SR vs.\ our 23.25\%) and surpasses $\#3$ $\pi_{0.5}$ (36.00\% / 21.50\%, $+2.34$\,pp PS / $+1.75$\,pp SR), $\#4$ \texttt{XR-1} (28.50\% / 18.50\%), $\#5$ $\Psi_0$ (23.00\% / 12.00\%), \texttt{GPT-6-Astra} (15.00\% / 4.80\%), and \texttt{GR00T N1.7} (7.60\% / 1.90\%) on both PS and SR. On Industry (\texttt{I}, $n{=}200$), \dobot\ reaches \textbf{46.12\% PS / 28.50\% SR}, exceeding every published baseline ($+11.0$\,pp over \texttt{Xiaomi-Robotics-1}'s 35.10\%). Compared against $\#1$ \texttt{Xiaomi-Robotics-1} (44.00\% / 30.80\%, pretrained on $>100{,}000$\,h of real-world trajectories), \dobot\ uses \textbf{0\,h of external robot pretraining} and only \textbf{18.74\,h} of official \texttt{Main-44} demonstrations ($\sim$5,336$\times$ fewer robot trajectory hours, noting both fine-tune on the same 50 official sim demos/task).
  \item \textbf{Late-Training Scaling and $N{=}40\to 800$ Evaluation Convergence:} On the matched $40{\times}2$ checkpoint-selection sweep (\texttt{med4\_ode8}, $r{=}4.2$), strict PS climbs monotonically from \textbf{39.82\%} at \texttt{s42k} ($n{=}78$ non-error episodes) to \textbf{41.49\%} at \texttt{s48k} ($n{=}80$) and \textbf{43.52\%} at \texttt{s51k} ($n{=}80$; 40-task paired bootstrap \texttt{s51k} vs.\ \texttt{s42k}, comparing 43.52\% against the 40-task \texttt{s42k} mean 38.82\% that scores the 2 un-retried \texttt{O09} error slots as 0.0: $+4.69$\,pp, 95\% CI $[-7.81, +16.72]$, $p_{\mathrm{boot}}{=}0.781$; \texttt{s51k} vs.\ \texttt{s48k}: $+2.03$\,pp, CI $[-7.93, +11.78]$), even after offline validation L1 flattens near $0.036\text{--}0.037$ (Figure~\ref{fig:scaling}a). Tracking cumulative performance of \texttt{s51k} across $N{=}40, 80, 120, 200, 400, 600, 800$ (Figure~\ref{fig:scaling}d) shows \textbf{43.47 $\to$ 43.52 $\to$ 43.44 $\to$ 41.60 $\to$ 38.71 $\to$ 38.53 $\to$ 38.34\%} PS (\textbf{30.00 $\to$ 28.75 $\to$ 28.33 $\to$ 27.50 $\to$ 23.75 $\to$ 23.67 $\to$ 23.25\%} SR): stratified 95\% CI width tightens from 18.01\,pp ($n{=}80$) to 4.36\,pp ($N{=}800$), settling within 0.37\,pp past $N{=}400$. This curve documents an $\sim$5\,pp upward variance on small $n{=}40/80$ sweeps and underscores why full 800-episode evaluation is necessary on long-horizon humanoid benchmarks.
  \item \textbf{Zero Whole-Body Falls Across 800 Official and 1,432 Total Episodes:} \dobot\ records \textbf{0/800} falls on the official \texttt{Main-40} benchmark, \textbf{0/1,170} across all unique 180\,s \texttt{V3/V3.5} sweeps (1,167 at $r{=}4.2$ plus 3 at $r{=}3.2$), \textbf{0/1,420} across all harvested \texttt{Main-40} evaluations (adding 250 earlier 60\,s runs), and \textbf{0/1,432} combined including 12 official \texttt{Wuji-8} evaluations (0.00\% fall rate), confirming that coupling OT-CFM chunks with the FP32 DiT guard and calibrated SONIC rate limiter preserves bipedal balance across long horizons.
  \item \textbf{Task Mastery Spectrum and Cross-Checkpoint Diagnostic Oracles:} Across the full 800 episodes of single checkpoint \texttt{s51k}, \textbf{all 40/40 tasks} score $>0\%$ (zero always-zero tasks; \texttt{O06} reaches 21.8\% and \texttt{R09} reaches 11.3\%) and \textbf{26/40 tasks} achieve $\ge 1$ full 100\% solve (2 mastered at $\ge 80\%$ SR: \texttt{I03} 86.4\% / 80\% SR and \texttt{O01} 80.9\% / 80\% SR; 10 strong at 40--75\% SR; 14 stochastic at 5--35\% SR; 14 partial-only at 0\% SR). Separately, evaluating the three late checkpoints (\texttt{s42k}, \texttt{s48k}, \texttt{s51k}) on their paired $40{\times}2$ baselines yields two diagnostic upper bounds: the maximum \emph{checkpoint 2-episode mean} per task gives \textbf{63.21\% PS} (17/40 tasks at 100\%), while the maximum \emph{single episode} across $\le 6$ rollouts/task reaches \textbf{73.23\% PS} and \textbf{23/40 (57.5\%) tasks solved} (Figure~\ref{fig:main40}b). Neither oracle represents a single deployable checkpoint, yet together they show broad skill capacity alongside domain-level checkpoint oscillation.
\end{enumerate}

\subsection{Five-Finger Dexterous Manipulation and Tactile Invariance (\texttt{Wuji-8 V3})}
\label{sec:wuji_results}

\begin{figure*}[t]
  \centering
  \includegraphics[width=\textwidth]{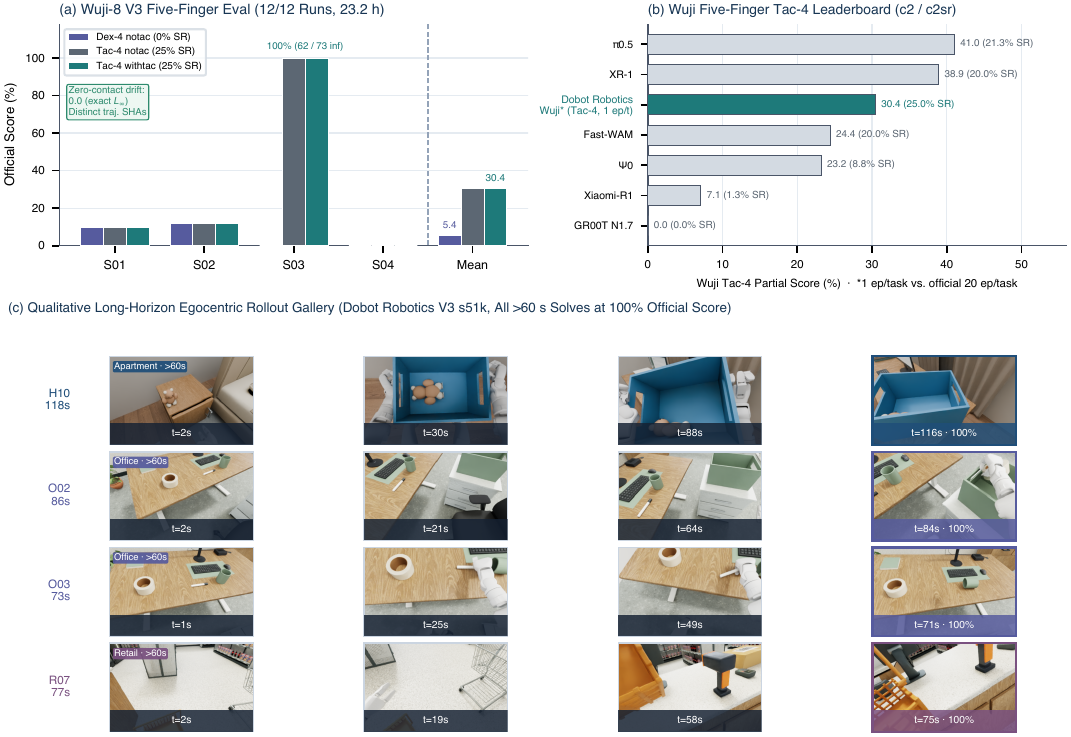}
  \caption{\textbf{Five-finger \texttt{Wuji-8 V3} tactile evaluation and long-horizon egocentric rollout gallery.} (a)~\texttt{Wuji-8 V3} (\texttt{s32k}, 12 official runs): \texttt{Tac-4 notac} and \texttt{Tac-4 withtac} both achieve \textbf{30.44\% PS / 25.0\% SR} with \texttt{S03} (bimanual broom-and-dustpan sweeping) solved at 100\% (62 vs.\ 73 inferences, distinct trajectory SHA-256 hashes confirming active contact modulation, and exact $0.0$ $L_\infty$ zero-contact drift). (b)~Apples-to-apples comparison on the Wuji five-finger \texttt{Tac-4} subset (\texttt{c2}/\texttt{c2sr}, 1 ep/task vs.\ official 20 ep/task). (c)~Qualitative egocentric keyframes from four $>60$\,s 100\%-solved \texttt{Main-40} episodes of \dobot\ \texttt{V3 s51k}: \texttt{H10} (118\,s), \texttt{O02} (86\,s), \texttt{O03} (73\,s), and \texttt{R07} (77\,s).}
  \label{fig:wuji}
\end{figure*}

Table~\ref{tab:wuji} and Figure~\ref{fig:wuji} evaluate \dobot\ \texttt{Wuji-8 V3} (\texttt{s32k}, 23.2\,h on 6-GPU DDP, 104-D actions) across all 12 official runs covering \texttt{Dex-4} (no tactile) and \texttt{Tac-4} (with tactile disabled vs.\ enabled), alongside qualitative long-horizon rollouts from \texttt{Main-40}.

\begin{table}[t]
  \centering
  \footnotesize
  \setlength{\tabcolsep}{2.6pt}
  \caption{\textbf{Five-finger \texttt{Wuji-8 V3} (\texttt{s32k}, 12 official runs) and official \texttt{Tac-4} (Wuji \texttt{c2}) context~\citep{humanoiddojo2026leaderboard}.} \dobot\ maintains identical 30.44\% PS / 25.0\% SR between \texttt{notac} and \texttt{withtac} (solving \texttt{S03} sweeping at 100\% with distinct active-contact trajectories and exact $0.0$ zero-contact drift), whereas most baselines drop sharply when tactile inputs are added.}
  \label{tab:wuji}
  \resizebox{\columnwidth}{!}{%
  \begin{tabular}{@{}lcccccc@{}}
    \toprule
    \textbf{Model / Condition} & \textbf{S01} & \textbf{S02} & \textbf{S03} & \textbf{S04} & \textbf{Mean PS} & \textbf{SR} \\
    \midrule
    \dobot\ \texttt{Dex-4 notac} ($n{=}4$) & 10.0 & 11.8 & 0.0 & 0.0 & 5.44\% & 0.0\% \\
    \rowcolor{dobotrow}
    \textbf{\dobot\ \texttt{Tac-4 notac}} ($n{=}4$) & 10.0 & 11.8 & \textbf{100.0} & 0.0 & \textbf{30.44\%} & \textbf{25.0\%} \\
    \rowcolor{dobotrow}
    \textbf{\dobot\ \texttt{Tac-4 withtac}} ($n{=}4$) & 10.0 & 11.8 & \textbf{100.0} & 0.0 & \textbf{30.44\%} & \textbf{25.0\%} \\
    \midrule
    \multicolumn{7}{@{}l}{\scriptsize\emph{Official \hdojo\ \texttt{Tac-4} five-finger Wuji subset (\texttt{c2}, $N{=}80$ each):}} \\
    $\pi_{0.5}$ (official \texttt{Tac} Wuji) & 19.0 & 73.5 & 59.7 & 11.8 & 41.0\% & 21.3\% \\
    \texttt{XR-1} (official \texttt{Tac} Wuji) & 34.8 & 73.5 & 30.3 & 17.1 & 38.9\% & 20.0\% \\
    \texttt{Fast-WAM} (official \texttt{Tac} Wuji) & 10.0 & 82.4 & 0.0 & 5.3 & 24.4\% & 20.0\% \\
    $\Psi_0$ (official \texttt{Tac} Wuji) & 13.5 & 32.9 & 32.1 & 14.4 & 23.2\% & 8.8\% \\
    \texttt{Xiaomi-R1} (official \texttt{Tac} Wuji) & 4.3 & 1.8 & 10.3 & 11.8 & 7.1\% & 1.3\% \\
    \texttt{GR00T N1.7} (official \texttt{Tac} Wuji) & 0.0 & 0.0 & 0.0 & 0.0 & 0.0\% & 0.0\% \\
    \bottomrule
  \end{tabular}}
\end{table}

Two patterns stand out. First, on official \hdojo\ \texttt{Tac} benchmarks, naive tactile conditioning often hurts five-finger performance relative to \texttt{Dex}: \texttt{Xiaomi-Robotics-1} drops from 32.7\% to 7.1\% PS ($-25.6$\,pp), \texttt{XR-1} drops from 45.6\% to 38.9\% ($-6.7$\,pp), and $\Psi_0$ drops from 29.5\% to 23.2\% ($-6.3$\,pp). In contrast, \dobot's \texttt{ContactGatedTacEncoder} exhibits \textbf{0.00\,pp degradation} between \texttt{Tac-4 notac} and \texttt{Tac-4 withtac} (both 30.44\% PS / 25.0\% SR, exceeding \texttt{Fast-WAM} 24.4\%, $\Psi_0$ 23.2\%, \texttt{Xiaomi-Robotics-1} 7.1\%, and \texttt{GR00T N1.7} 0.0\% on the five-finger \texttt{Tac-4} subset, while noting our $n{=}4$ sample size vs.\ official $N{=}80$). Second, distinct trajectory manifest SHA-256 digests and inference counts on \texttt{S03} (62 inferences without tactile vs.\ 73 with tactile) verify that the encoder actively modulates contact-phase actions once RMS pressure exceeds $\tau_c = 0.0018$ while preserving bit-exact $0.0$ zero-contact invariance prior to contact. Meanwhile, the gap between \texttt{Dex-4} (5.44\% PS) and \texttt{Tac-4} (30.44\% PS) reflects domain-level sensitivity on \texttt{S03} and highlights fine-grained pinch tasks (\texttt{S01}, \texttt{S02}, \texttt{S04}) as remaining open headroom under head-only RGB.

\section{Controlled Ablations and Negative Empirical Findings}
\label{sec:ablations}

\begin{figure*}[t]
  \centering
  \includegraphics[width=\textwidth]{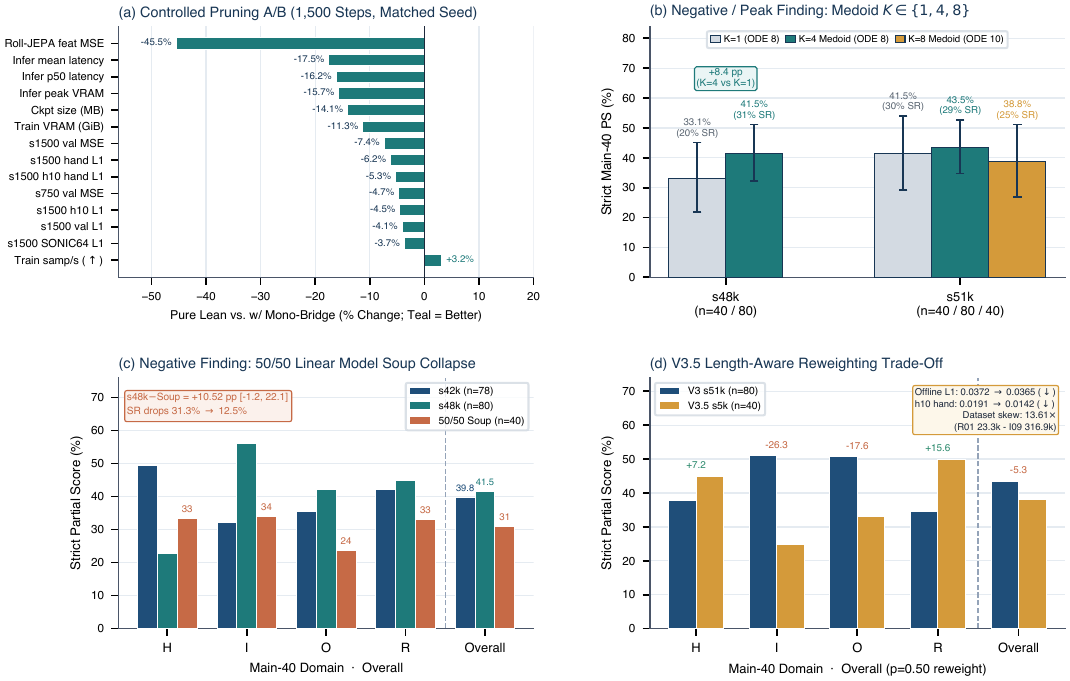}
  \caption{\textbf{Controlled ablations and negative empirical findings.} (a)~Matched from-scratch 2-GPU A/B test (1,500 steps, seed 2044): \emph{Pure Lean} outperforms \emph{w/ mono-bridge auxiliary} across all 14 measured validation, \rolljepa, latency, VRAM, throughput, and checkpoint-size metrics. (b)~Test-time geometric medoid $K{\in}\{1,4,8\}$ across \texttt{s48k} and \texttt{s51k}: $K{=}4$ (\texttt{ode8}) forms a consistent peak ($+8.39$\,pp over $K{=}1$ on \texttt{s48k}; $+4.75$\,pp over $K{=}8$ on \texttt{s51k}). (c)~Negative finding: 50/50 linear Model Soup (\texttt{s42k+s48k}) collapses by $-10.52$\,pp PS ($p_{\mathrm{boot}}{=}0.961$) and cuts SR from 31.3\% to 12.5\%. (d)~Negative finding: \texttt{V3.5} square-root length reweighting ($\alpha{=}0.5$) improves offline L1 ($0.0372 \to 0.0365$) and \texttt{h10\_hand} ($0.0191 \to 0.0142$) and lifts \texttt{H}/\texttt{R}, yet drops overall closed-loop PS by $-5.27$\,pp due to \texttt{I}/\texttt{O} regressions.}
  \label{fig:ablations}
\end{figure*}

A central goal of this study is isolating which architectural, optimization, and inference choices actually improve closed-loop humanoid loco-manipulation and reporting negative results transparently (Figure~\ref{fig:ablations}, Tables~\ref{tab:pruning} and~\ref{tab:ablations}).

\subsection{Pruning an Auxiliary World-Model Bridge: Hot-Unplugging Trap vs.\ From-Scratch A/B}
\label{sec:ablation_pruning}

Earlier prototypes injected an auxiliary mono-bridge world-model residual into the DiT conditioning stream via a learned gate $\tanh(\mathrm{wm\_gate})$. We conducted a two-part controlled audit to test whether this auxiliary module helps or hinders performance (Table~\ref{tab:pruning}, Figure~\ref{fig:ablations}a).

\paragraph{Part 1: The Hot-Unplugging Trap.}
On a trained checkpoint with the auxiliary bridge (\texttt{p3 s10000}), the learned gate nearly vanished: $|\tanh(\mathrm{wm\_gate})|$ had mean \textbf{0.0085}, 99th percentile 0.0659, range $[-0.0727, 0.0756]$, and only 3.71\% of channels exceeded $0.05$. Despite this near-zero magnitude, zeroing the auxiliary residual post-hoc degraded 12-task slice SR by 25--33\,pp ($58.3\%/66.7\% \to 33.3\%$, PS $67.6/70.4 \to 43.2$, \texttt{val\_mse} $0.00459 \to 0.00567$, \texttt{h10\_hand\_l1} $0.01146 \to 0.02027$). Even a 0.85\% residual shifts pre-LayerNorm activation variance, so downstream layers become co-adapted to its presence; post-hoc zeroing therefore gives a misleading signal about whether the module is beneficial.

\paragraph{Part 2: Matched From-Scratch 2-GPU A/B (1,500 Steps, Seed 2044).}
Removing the mono-bridge residual \emph{before} training from scratch under identical data, seed, and hyperparameters reverses the conclusion decisively (Table~\ref{tab:pruning}). \textbf{Pure Lean (Arm B)} outperforms \textbf{w/ mono-bridge auxiliary (Arm A)} on every measured accuracy and systems metric: validation MSE drops by $-7.4\%$ ($0.00925 \to 0.00857$), near-horizon hand L1 drops by $-5.3\%$ ($0.05581 \to 0.05287$), \rolljepa\ feature MSE drops by $-45.5\%$ ($0.0213 \to 0.0116$), \texttt{med4\_ode8} inference latency drops by $-17.5\%$ ($367.0 \to 302.6$\,ms), peak inference VRAM drops by $-15.7\%$ ($9,324 \to 7,864$\,MiB), training VRAM drops by $-11.3\%$ ($14.2 \to 12.6$\,GiB), checkpoint size shrinks by $-14.1\%$ ($1,509 \to 1,296$\,MB), and training throughput increases by $+3.2\%$ ($6.3 \to 6.5$\,samp/s), while both preserve exact $0.0$ zero-contact tactile drift and 0 falls. This result motivated adopting Pure Lean for all \dobot\ V3 runs.

\begin{table}[t]
  \centering
  \footnotesize
  \setlength{\tabcolsep}{3.0pt}
  \caption{\textbf{Controlled from-scratch pruning A/B (2-GPU vs.\ 2-GPU, 1,500 steps, seed 2044).} Removing the auxiliary mono-bridge residual before training (\emph{Pure Lean}) improves every validation, latency, memory, and storage metric simultaneously.}
  \label{tab:pruning}
  \resizebox{\columnwidth}{!}{%
  \begin{tabular}{@{}lccc@{}}
    \toprule
    \textbf{Metric (1,500 Steps, Seed 2044)} & \textbf{w/ Mono-Bridge} & \textbf{Pure Lean} & \textbf{Delta} \\
    \midrule
    \texttt{s750} Validation MSE ($\downarrow$) & 0.01013 & \textbf{0.00965} & $-4.7\%$ \\
    \texttt{s1500} Validation MSE ($\downarrow$) & 0.00925 & \textbf{0.00857} & \textbf{$-7.4\%$} \\
    \texttt{s1500} Validation L1 ($\downarrow$) & 0.05890 & \textbf{0.05648} & $-4.1\%$ \\
    \texttt{s1500} Near-Horizon \texttt{h10} L1 ($\downarrow$) & 0.05183 & \textbf{0.04950} & $-4.5\%$ \\
    \texttt{s1500} \texttt{h10} Hand L1 ($\downarrow$) & 0.05581 & \textbf{0.05287} & \textbf{$-5.3\%$} \\
    \texttt{s1500} SONIC64 / Hand L1 ($\downarrow$) & 0.0591 / 0.0579 & \textbf{0.0570 / 0.0543} & $-3.7 / -6.2\%$ \\
    \texttt{s1500} \rolljepa\ Feature MSE ($\downarrow$) & 0.02130 & \textbf{0.01160} & \textbf{$-45.5\%$} \\
    \midrule
    Inference Mean / p50 (\texttt{med4\_ode8}, ms) & 367.0 / 363.3 & \textbf{302.6 / 304.6} & \textbf{$-17.5 / -16.2\%$} \\
    Peak Inference VRAM (MiB) & 9,324 & \textbf{7,864} & \textbf{$-15.7\%$} \\
    Training VRAM (GiB) / Samp/s & 14.2 / 6.3 & \textbf{12.6 / 6.5} & $-11.3\% / +3.2\%$ \\
    Sparse Checkpoint Size (MB) & 1,509 & \textbf{1,296} & $-14.1\%$ \\
    Zero-Contact Tactile Drift (det / sto) & 0.0 / 0.0 & \textbf{0.0 / 0.0} & Exact 0.0 \\
    \bottomrule
  \end{tabular}}
\end{table}

\subsection{Horizon Truncation (\texorpdfstring{60\,s vs.\ 180\,s}{60 s vs. 180 s}) and SONIC Rate Calibration}
\label{sec:ablation_horizon}

Early diagnostic sweeps at a truncated 60\,s horizon with conservative slew cap $r{=}3.2\,\mathrm{s}^{-1}$ plateaued at 27.27\%--29.37\% PS (\texttt{s18k}: 27.27\%, \texttt{s24k}: 28.98\%, \texttt{s30k}: 29.37\%, \texttt{s36k}: 28.10\%; Table~\ref{tab:ablations}). Two distinct mechanisms caused this artificial ceiling:
\begin{itemize}
  \item \textbf{60\,s Horizon Truncation:} Analyzing completion timestamps across all \textbf{186} official solves ($N{=}800$, 0 missing \texttt{sim\_s}, min 5.92\,s, median 38.27\,s, mean 63.65\,s) shows that 126 finish within 60\,s (73 in $\le 30$\,s, 53 in 30--60\,s) while \textbf{32.3\%} (60/186: 23 in 60--120\,s and 37 in 120--180\,s; alongside 9/23 = 39.1\% on baseline \texttt{s51k} $n{=}80$ and 12/25 = 48.0\% on \texttt{s48k} $n{=}80$) complete strictly between 60\,s and 180\,s (Figure~\ref{fig:scaling}b). Representative multi-stage solves such as \texttt{H10} (118.1\,s), \texttt{I02} (103.2\,s), \texttt{O02} (85.9\,s and 161.0\,s), \texttt{O03} (72.5\,s), \texttt{O04} (120.6\,s), and \texttt{R07} (76.8\,s) are truncated before completion at 60\,s.
  \item \textbf{SONIC Rate Over-Damping ($r{=}3.2 \to 4.2\,\mathrm{s}^{-1}$):} In a paired 3-task 180\,s probe on \texttt{s30k} (\texttt{H06}, \texttt{I06}, \texttt{R05}; Figure~\ref{fig:scaling}c), raising $r$ from $3.2$ to $4.2\,\mathrm{s}^{-1}$ increases mean PS from \textbf{32.24\%} (\texttt{0.0, 24.0, 72.7}, 0\% SR) to \textbf{70.91\%} (\texttt{100.0, 40.0, 72.7}, 33.3\% SR) with 0 falls.
\end{itemize}

\begin{table*}[t]
  \centering
  \footnotesize
  \setlength{\tabcolsep}{3.0pt}
  \caption{\textbf{Complete controlled ablation registry across horizon, rate limit, test-time medoid $K$, Model Soup, and \texttt{V3.5} length reweighting.} All \texttt{Main-40} rows use strict scoring (\texttt{REVIEW=0}, \texttt{ERROR} deduplicated); paired differences use 10,000-resample task-level bootstrap.}
  \label{tab:ablations}
  \resizebox{\textwidth}{!}{%
  \begin{tabular}{@{}llcccccc@{}}
    \toprule
    \textbf{Study} & \textbf{Configuration} & \textbf{Eps ($n$)} & \textbf{Strict PS (\%)} & \textbf{95\% CI (PS)} & \textbf{Strict SR (\%)} & \textbf{Falls} & \textbf{Key Finding / Paired Diff} \\
    \midrule
    \multirow{4}{*}{60\,s Scaling ($r{=}3.2$)}
      & \texttt{V3 s18k} (60\,s) & 40 & 27.27 & [16.09, 39.50] & 17.50 (7/40) & 0 & Truncated at 60\,s \\
      & \texttt{V3 s24k} (60\,s) & 39 & 28.98 & [18.33, 40.68] & 15.38 (6/39) & 0 & 1 \texttt{REVIEW} (valid 29.74\%) \\
      & \texttt{V3 s30k} (60\,s) & 80 & 29.37 & [21.78, 37.27] & 16.25 (13/80) & 0 & Artificial 60\,s ceiling \\
      & \texttt{V3 s36k} (60\,s) & 79 & 28.10 & [20.78, 35.63] & 13.92 (11/79) & 0 & 2 \texttt{REVIEW} (valid 28.83\%) \\
    \midrule
    \multirow{2}{*}{Rate Probe (180\,s)}
      & \texttt{V3 s30k} $r{=}3.2\,\mathrm{s}^{-1}$ (\texttt{H06/I06/R05}) & 3 & 32.24 & [0.00, 72.73] & 0.00 (0/3) & 0 & Over-damped upper body \\
      & \texttt{V3 s30k} $r{=}4.2\,\mathrm{s}^{-1}$ (\texttt{H06/I06/R05}) & 3 & \textbf{70.91} & [40.00, 100.0] & \textbf{33.33 (1/3)} & 0 & $+38.67$\,pp (\texttt{H06} $0 \to 100$) \\
    \midrule
    \multirow{5}{*}{Medoid $K$ (180\,s)}
      & \texttt{V3 s48k} $K{=}1$, \texttt{ode8} & 40 & 33.09 & [21.83, 45.08] & 20.00 (8/40) & 0 & Single stochastic draw \\
      & \texttt{V3 s48k} $K{=}4$, \texttt{ode8} & 80 & \textbf{41.49} & [32.33, 51.16] & \textbf{31.25 (25/80)} & 0 & $+8.39$\,pp $[-4.7, +22.0]$ vs.\ $K{=}1$ \\
      & \texttt{V3 s51k} $K{=}1$, \texttt{ode8} & 40 & 41.52 & [29.14, 53.96] & 30.00 (12/40) & 0 & Single stochastic draw \\
      & \texttt{V3 s51k} $K{=}4$, \texttt{ode8} (baseline) & 80 & \textbf{43.52} & [34.68, 52.69] & 28.75 (23/80) & 0 & Peak: $+1.99$\,pp vs.\ $K{=}1$ \\
      & \texttt{V3 s51k} $K{=}8$, \texttt{ode10} (sweep40)$^\ast$ & 40 & 38.76 & [26.94, 51.16] & 25.00 (10/40) & 0 & $-4.75$\,pp $[-15.7, +5.9]$ vs.\ $K{=}4$ \\
    \midrule
    \multirow{2}{*}{Negative Findings}
      & \texttt{Soup 50/50 (s42k+s48k)}, $K{=}4$ & 40 & 30.96 & [21.18, 41.48] & 12.50 (5/40) & 0 & \textbf{$-10.52$\,pp} vs.\ \texttt{s48k} ($p{=}0.961$) \\
      & \texttt{V3.5 s5000} ($\alpha{=}0.5$), $K{=}4$ & 40 & 38.25 & [26.95, 49.95] & 20.00 (8/40) & 0 & \textbf{$-5.27$\,pp} vs.\ \texttt{s51k} (valid 39.23\%) \\
    \bottomrule
  \end{tabular}}
  \\[2pt]
  \raggedright\scriptsize $^\ast$Pooled with an earlier 3-task probe (\texttt{I05/O05/R04}, 68.06\% PS), \texttt{s51k med8\_ode10} is 40.81\% ($n{=}43$); skipping intermediate $240{\times}320$ resize on those 3 tasks (\texttt{natres} $480{\times}640$) yielded 55.36\% PS (33.3\% SR).
\end{table*}

\subsection{Test-Time Geometric Medoid \texorpdfstring{$K \in \{1, 4, 8\}$}{K in {1, 4, 8}}}
\label{sec:ablation_medoid}

Comparing $K \in \{1, 4, 8\}$ reveals an inverted-U curve peaking at $K{=}4$ (\texttt{ode8}; Figure~\ref{fig:ablations}b, Table~\ref{tab:ablations}). On \texttt{s48k}, raising $K$ from $1$ to $4$ increases PS by $+8.39$\,pp ($33.09\% \to 41.49\%$, paired CI $[-4.71, +21.95]$, $p_{\mathrm{boot}}{=}0.888$) and SR from $20.0\%$ to $31.25\%$. On \texttt{s51k}, $K{=}4$ ($43.52\%$) exceeds both $K{=}1$ ($41.52\%$, $+1.99$\,pp) and $K{=}8, S{=}10$ ($38.76\%$ on the 40-task sweep, $+4.75$\,pp, $p_{\mathrm{boot}}{=}0.807$). At $K{=}1$, outlier noise seeds occasionally push grasps off target; at $K{=}8$, aggressive mode-centering over-suppresses valid exploratory diversity on contact-rich tasks while adding DiT compute. In addition, a 3-task native-resolution probe (\texttt{I05}, \texttt{O05}, \texttt{R04} under \texttt{med8\_ode10}) showed mixed results when bypassing the $240{\times}320$ intermediate resize ($68.06\% \to 55.36\%$, with \texttt{R04} rising $66.7 \to 100.0$ while \texttt{O05} fell $100.0 \to 28.6$), confirming our retention of the trained $240{\times}320 \to 288{\times}384$ pipeline.

\subsection{Negative Finding I: Linear Model Soup Collapse and Bilinear LoRA Failure Algebra}
\label{sec:ablation_soup}

Because \texttt{s42k} (39.82\% PS; \texttt{H} 49.58\%) and \texttt{s48k} (41.49\% PS; \texttt{I} 56.22\%) lie along the same single-GPU cosine trajectory and exhibit strong domain complementarity, a natural hypothesis is that 50/50 parameter averaging (Model Soup~\citep{wortsman2022modelsoups,izmailov2018swa}) might capture part of the cross-checkpoint oracle. Instead, \texttt{soup\_s42k\_s48k\_50\_50} \textbf{collapses} to \textbf{30.96\% PS / 12.50\% SR} ($n{=}40$, only 5/40 solved; paired diff vs.\ \texttt{s48k}: \textbf{$-10.52$\,pp}, 95\% CI $[-22.08, +1.23]$, $p_{\mathrm{boot}}(\text{s48k} > \text{soup}) = 0.9611$; Figure~\ref{fig:ablations}c).

\paragraph{Bilinear LoRA Cross-Term Algebra.}
Averaging LoRA factors $(A_1, B_1)$ and $(A_2, B_2)$ separately with weight $\lambda = \tfrac{1}{2}$ does \emph{not} average the effective weight updates $\Delta W_k = \frac{\alpha}{r} B_k A_k$:
\begin{equation}
  \begin{aligned}
  \Delta W_{\mathrm{soup}} &= \frac{\alpha}{r}\left(\frac{B_1 + B_2}{2}\right)\left(\frac{A_1 + A_2}{2}\right) \\
  &= \frac{1}{4}\Delta W_1 + \frac{1}{4}\Delta W_2 + \frac{\alpha}{4r}\underbrace{\big(B_1 A_2 + B_2 A_1\big)}_{\text{untrained bilinear cross-terms}}.
  \end{aligned}
  \label{eq:lora_soup}
\end{equation}
Whenever the low-rank subspaces of $A_k$ and $B_k$ rotate between steps 42k and 48k, Eq.~\eqref{eq:lora_soup} attenuates the intended linear average by half and injects untrained rank-$2r$ interference $B_1 A_2 + B_2 A_1$ across every adapted attention, GatedDeltaNet, and MLP layer. Compounded by feature rotation in the unfrozen vision tower and nonlinear AdaLN-Zero scale/shift modulation across 14 DiT layers, naive parameter interpolation leaves the linear mode connectivity basin~\citep{frankle2020lmc} even between late checkpoints of the same run. Merging LoRA updates in full weight space ($\frac{1}{2}(\Delta W_1 + \Delta W_2)$) or distilling into a single student remains a cleaner direction for future work.

\subsection{Negative Finding II: Length-Aware Task Reweighting (\texttt{V3.5}) and Offline-vs-Closed-Loop Divergence}
\label{sec:ablation_v35}

Because \texttt{Main-40} frame counts span $13.61\times$ from \texttt{R01} (23,279 frames) to \texttt{I09} (316,912 frames), uniform task-level sampling ($\alpha{=}0.0$ in \texttt{V3}) samples frames from long tasks less frequently than from short tasks. In \texttt{V3.5}, we warm-started from \texttt{V3 s51k} and trained with square-root length-aware sampling $P(\text{task}) \propto N_{\text{task}}^{0.5}$ ($\alpha{=}0.5$, LR $3{\times}10^{-5}$, EMA $0.9995$).

At \texttt{s5000} (12.1\,h), \texttt{V3.5} improved \emph{every} offline validation metric over \texttt{V3 s51k}: \texttt{val\_mse} dropped from $0.00685$ to \textbf{0.00614} ($-10.3\%$), \texttt{val\_l1} from $0.03719$ to \textbf{0.03648}, \texttt{h10\_l1} from $0.03057$ to \textbf{0.02938}, and \texttt{h10\_hand\_l1} from $0.01906$ to \textbf{0.01416} ($-25.7\%$). Yet in complete 40/40 closed-loop evaluation, \texttt{V3.5 s5000} fell from 43.52\% to \textbf{38.25\% PS / 20.00\% SR} (valid $n{=}39$: 39.23\% / 20.51\%; paired diff vs.\ \texttt{s51k}: $-5.27$\,pp, CI $[-19.29, +8.80]$; Figure~\ref{fig:ablations}d). Per-domain results reveal a sharp trade-off: \texttt{Apartment} rose $+7.21$\,pp ($37.79 \to 45.00\%$) and \texttt{Retail} rose $+15.55$\,pp ($34.48 \to 50.03\%$), whereas \texttt{Industry} dropped $-26.26$\,pp ($51.01 \to 24.75\%$) and \texttt{Office} dropped $-17.57$\,pp ($50.78 \to 33.21\%$). Reweighting shifted gradient density toward longer multi-phase episodes and perturbed precision-sensitive \texttt{I}/\texttt{O} manipulation behaviors without improving overall closed-loop completion, reinforcing that offline action-chunk L1 is an unreliable proxy for closed-loop humanoid policy selection.

\section{Limitations, Open-Source Release, and Reproducibility}
\label{sec:limitations}

\paragraph{Limitations.}
Four boundaries bound the scope of our current results:
\begin{enumerate}
  \item \textbf{Comparison Scope and \texttt{Wuji-8} Sample Size:} While \texttt{Main-40} completes the full official 800/800 protocol (38.34\% PS / 23.25\% SR, stratified 95\% CI $[36.22, 40.58]$) using 0\,h of external robot pretraining ($\sim$5,336$\times$ fewer trajectory hours than \texttt{Xiaomi-Robotics-1}'s $>100{,}000$\,h real-world pretraining, with both fine-tuning on the same 50 official sim demos/task), \texttt{Xiaomi-Robotics-1} retains a $+5.66$\,pp PS / $+7.55$\,pp SR advantage at $N{=}800$, \texttt{Fast-WAM} retains higher SR (27.00\% vs.\ 23.25\%), and our \texttt{Wuji-8} sweep covers 12 official runs ($n{=}4$ per condition vs.\ official $N{=}80$).
  \item \textbf{Single-View Occlusion and Unsolved Tasks:} Head-only egocentric RGB suffers self-occlusion when the torso or forearms block small tabletop objects. While all 40/40 \texttt{Main-40} tasks score $>0\%$ across $N{=}800$ (26/40 solved $\ge 1$ time), 14/40 tasks (0\% SR, including \texttt{O06}, \texttt{R09}, and the 126.8\,s \texttt{I09}) and fine-pinch five-finger tasks (\texttt{S01}, \texttt{S02}, \texttt{S04}) remain open headroom without wrist feedback or higher visual resolution.
  \item \textbf{Multi-Task Checkpoint Oscillation:} The gap between single-checkpoint \texttt{s51k} (38.34\% at $N{=}800$; 43.52\% at $n{=}80$) and the diagnostic cross-checkpoint bounds (63.21\% best-of-3 mean / 73.23\% best episode) shows that late-stage gradient interference causes tasks to trade off across checkpoints, while naive weight averaging fails (Section~\ref{sec:ablation_soup}).
  \item \textbf{Simulation-Only Verification:} All 1,420 harvested \texttt{Main-40} episodes and 12 \texttt{Wuji-8} runs (1,432 total, 0 falls) execute in \hdojo\ (MuJoCo 3.3.1 + Isaac Sim 5.1). Physical Unitree G1 deployment requires additional sim-to-real visual randomization, latency profiling, and hardware safety interlocks.
\end{enumerate}

\paragraph{Open-Source Release and Reproducibility.}
To satisfy \hdojo's open-source reproducibility standards~\citep{humanoiddojo2026leaderboard}, we release the complete standalone \dobot\ repository under the \textbf{Apache-2.0} license, containing zero external proprietary dependencies, zero hardcoded paths or credentials, end-to-end synthetic unit tests (\texttt{pytest -q tests/\allowbreak test\_dojo\_lean.py}), parameterized training launchers (\texttt{configs/}), official \texttt{AF\_UNIX} serving and checkpoint diagnostics (\texttt{scripts/\allowbreak serve.py}, \texttt{scripts/\allowbreak eval\_checkpoint.py}), checkpoint SHA-256 digests (\texttt{MODEL\_CARD.md}), the complete official 800-episode audit archive (\texttt{reports/\allowbreak main40\_800ep\_eval\_report.md} and \texttt{reports/\allowbreak main40\_800ep\_summary.json}), verified JSON evaluation receipts (\texttt{paper/data/}), and automated regeneration scripts (\texttt{paper/\allowbreak scripts/\allowbreak generate\_figures.py}, \texttt{paper/\allowbreak scripts/\allowbreak refresh\_from\_800ep.py}).

\FloatBarrier
\section{Conclusion}
\label{sec:conclusion}

We presented \textbf{\dobot}, a lean vision-language flow-matching stack for 50\,Hz whole-body humanoid loco-manipulation from head-only egocentric RGB trained with \textbf{zero external robot-action pretraining}. Starting solely from general-purpose \texttt{Qwen3.5-4B} and fine-tuning on 18.74\,h of official \texttt{Main-44} demonstrations ($\sim$5,336$\times$ fewer robot trajectory hours than \texttt{Xiaomi-Robotics-1}'s $>100{,}000$\,h real-world pretraining, noting both fine-tune on the same 50 sim demos/task), \dobot\ combines an unfrozen ViT and language LoRA ($r{=}32$) with a 14-layer FP32 OT-CFM Action-Chunk DiT, strictly training-only \rolljepa\ and \texttt{ProgressHead} regularizers, a provably zero-drift \texttt{ContactGatedTacEncoder}, and test-time $K{=}4$ geometric-medoid Heun ODE sampling with calibrated SONIC rate limiting. Trained in 56.3\,h on a single B300 GPU, one frozen checkpoint completes the full official 800-episode \texttt{Main-40} benchmark at \textbf{38.34\% PS / 23.25\% SR} (stratified 95\% CI $[36.22, 40.58]$; valid-only 38.68\%), exceeding \texttt{Fast-WAM} PS (38.1\%) and surpassing $\pi_{0.5}$ (36.0\% / 21.5\%) on both PS and SR, leading Industry at \textbf{46.12\%}, and maintaining \textbf{0/800 official falls} (\textbf{0/1,170} unique 180\,s; \textbf{0/1,432} total). On five-finger \texttt{Wuji-8} \texttt{Tac-4}, \dobot\ reaches \textbf{30.44\% PS / 25.0\% SR} with zero tactile degradation and exact $0.0$ zero-contact drift. Together with six controlled ablations and negative empirical findings, our open-source Apache-2.0 release establishes a reproducible zero-robot-pretraining baseline for whole-body humanoid VLA research.

{\small
\setlength{\bibsep}{2.0pt plus 0.4pt}
\bibliographystyle{unsrtnat}
\bibliography{references}
}

\clearpage
\appendix

\section{Proof of Proposition~\ref{prop:zero_drift}}
\label{app:proof}
\begin{proof}
Let $M_t$ be any tactile tensor canonicalized to $[0, 1]^{C_h \times H_{\mathrm{tac}} \times W_{\mathrm{tac}}}$ with $C_h \in \{1, 2\}$ via clamping and \texttt{nan\_\allowbreak to\_num}, and let $c_t = \max_{c} \|M_t^{(c)}\|_F / \sqrt{H_{\mathrm{tac}} W_{\mathrm{tac}}}$ (Eq.~\eqref{eq:rms_contact}).

\emph{Case 1 ($M_t = \varnothing$).} In \texttt{encode\_condition()}, when \texttt{tac\_map is None} (or \texttt{enable\_tactile} is disabled), the tactile branch sets $r_{\mathrm{tac}} = \varnothing$ and skips additive injection into both $P_{\mathrm{prop}}$ and $\mathbf{g}$, yielding baseline conditioning $(\mathbf{c}_{\mathrm{tok}}(\varnothing), \mathbf{g}(\varnothing))$.

\emph{Case 2 ($M_t \neq \varnothing$ with $c_t \le \tau_c$).} Because $c_t \le \tau_c$, the boolean mask $a_t = \mathbf{1}[c_t > \tau_c]$ evaluates to \texttt{False}. Both the smooth ramp gate $g_{\mathrm{tac}}(c_t) = \mathbf{1}[c_t > \tau_c]\,\sigma(20(c_t - \tau_c))$ and the output residual $r_{\mathrm{tac}} = \texttt{torch.where}(a_t,\, g_{\mathrm{tac}} \cdot (W_{\mathrm{out}} z_{\mathrm{tac}} + b_{\mathrm{out}}),\, \mathbf{0})$ select the literal $+0.0$ branch elementwise. Consequently, even if $W_{\mathrm{out}}$ and $b_{\mathrm{out}}$ carry arbitrary finite values after training, $r_{\mathrm{tac}} = \mathbf{0}$ bit-exactly without \texttt{0 * NaN} contamination.

Next, in IEEE-754 floating-point arithmetic, multiplying $\mathbf{0}$ by any finite scaling parameter $\gamma_{\mathrm{tac}}$ yields $\pm 0.0$, and adding $\pm 0.0$ to any finite floating-point element $v$ satisfies $v + 0.0 = v$ bit-identically (except signed zero $-0.0 + 0.0 = +0.0$, which has identical numeric value $0.0$). Hence $P_{\mathrm{prop}} + \gamma_{\mathrm{tac}} \odot \mathbf{0} = P_{\mathrm{prop}}$ and $\mathbf{g} + \mathbf{0} = \mathbf{g}$, establishing $\mathbf{c}_{\mathrm{tok}}(M_t) = \mathbf{c}_{\mathrm{tok}}(\varnothing)$ and $\mathbf{g}(M_t) = \mathbf{g}(\varnothing)$. Because the downstream FP32 DiT ODE integrator is a deterministic function of $(\mathbf{c}_{\mathrm{tok}}, \mathbf{g}, \mathbf{x}_0, S, \mathcal{S})$ under fixed initial noise $\mathbf{x}_0$ (either $\mathbf{x}_0 = \mathbf{0}$ or a fixed PRNG seed), every intermediate velocity evaluation and final action chunk is identical: $\|\hat{A}(M_t) - \hat{A}(\varnothing)\|_\infty = 0.0$.

Finally, at hot-attach initialization ($W_{\mathrm{out}} = \mathbf{0}$ and $b_{\mathrm{out}} = \mathbf{0}$), $W_{\mathrm{out}} z_{\mathrm{tac}} + b_{\mathrm{out}} = \mathbf{0}$ for every finite bottleneck feature $z_{\mathrm{tac}}$, so $r_{\mathrm{tac}} = \mathbf{0}$ identically for arbitrary active contact pressures $c_t > \tau_c$ as well.
\end{proof}

\section{Serving Protocol and Wire-Contract Specification}
\label{app:wire_contract}

To support reproducible evaluation across official \hdojo\ suites (\texttt{Main}, \texttt{Dex}, \texttt{Tac}) without external framework dependencies, \dobot\ implements a self-contained serving contract in \texttt{dojo\_policy/\allowbreak contracts.py}, \texttt{dojo\_policy/\allowbreak sonic\_adapter.py}, and \texttt{scripts/\allowbreak serve.py}.

\paragraph{Joint Ordering Permutations.}
Official \hdojo\ datasets and evaluators use three distinct 7-DoF per-hand indexings for Dex3-1 hands:
\begin{itemize}
  \item \emph{Official State Order} (\texttt{state\_joint\_names}): \texttt{[index\_0, index\_1, middle\_0, middle\_1, thumb\_0, thumb\_1, thumb\_2]}.
  \item \emph{Official Action Wire Order} (\texttt{sonic64+hands14} columns \texttt{64:78}): \texttt{[thumb\_0, thumb\_1, thumb\_2, index\_0, index\_1, middle\_0, middle\_1]}.
  \item \emph{Canonical Internal Order}: \texttt{[thumb\_0, thumb\_1, thumb\_2, middle\_0, middle\_1, index\_0, index\_1]}.
\end{itemize}
Exact bijective index permutations (\texttt{DEX3\_HD\_STATE\_\allowbreak TO\_ACTION\_PERM} $= (4,5,6,0,1,2,3)$ with inverse $(3,4,5,6,0,1,2)$, alongside the self-inverse involutive permutation \texttt{DEX3\_CANON\_\allowbreak TO\_HD\_PERM} $= (0,1,2,5,6,3,4)$) ensure lossless conversion across state observation, training targets, and closed-loop actuator commands. For Wuji five-finger tasks, the 72-D state follows \texttt{body29 + left20 + right20 + gravity3} and outputs 104-D \texttt{sonic64+wuji40} targets clamped to anatomical finger bounds (abduction $[-0.35, 0.35]$\,rad, MCP $[-0.10, 1.55]$\,rad, PIP $[-0.05, 1.60]$\,rad, DIP $[-0.05, 1.45]$\,rad).

\paragraph{\texttt{AF\_UNIX} IPC Wire Framing.}
The IPC server (\texttt{HumanoidDojoIPCServer}) and client (\texttt{HumanoidDojoIPCClient}) communicate over stream \texttt{AF\_UNIX} sockets using little-endian 8-byte unsigned length prefixes (\texttt{<Q}, capped at 128\,MiB) wrapping uncompressed NumPy \texttt{.npz} archives loaded strictly with \texttt{allow\_pickle=False}. Each episode begins with an \texttt{op="reset"} handshake (\texttt{api\_version=1}, \texttt{instruction}), replies \texttt{status="READY"}, and processes monotonically sequenced \texttt{op="predict"} frames carrying \texttt{(480, 640, 3)} \texttt{uint8} RGB, finite \texttt{float32} state (\texttt{46-D} or \texttt{72-D}), optional \texttt{tac\_map}, and integer \texttt{seed}, returning validated finite \texttt{float32} action chunks of shape \texttt{(action\_horizon, action\_dim)}. The factory entrypoint \texttt{scripts.serve:\allowbreak create\_trained\_policy} conforms directly to schema \texttt{humanoiddojo-eval-model-v1} at 50\,Hz.

\section{Complete 40-Task \texttt{Main-40} Evaluation Matrix}
\label{app:task40}

Table~\ref{tab:task40_full} reports exact per-task 50\,Hz training frame counts, mean demonstration durations, strict PS across \texttt{s42k} ($n{=}78$), \texttt{s48k} ($n{=}80$), \texttt{s51k} baseline ($n{=}80$), the completed official \texttt{s51k} 800-episode evaluation ($20$ episodes/task, listing exact 20-ep mean PS and solved count out of 20), \texttt{V3.5 s5000} ($n{=}40$), \texttt{Soup 50/50} ($n{=}40$), and the diagnostic \emph{Best ep (3 ckpt)} column (maximum single-episode PS across the $\le 6$ baseline episodes of \texttt{s42k}, \texttt{s48k}, and \texttt{s51k}; taking the maximum of the three 2-episode checkpoint means instead gives 63.21\% PS with 17/40 tasks at 100\%).

\begin{table*}[p]
  \centering
  \footnotesize
  \setlength{\tabcolsep}{3.1pt}
  \renewcommand{\arraystretch}{0.95}
  \caption{\textbf{Complete 40-task \texttt{Main-40} evaluation matrix (180\,s official horizon, strict scoring).} Bold indicates the highest $40{\times}2$ single-checkpoint mean among \texttt{s42k/s48k/s51k} (when nonzero) and 100.0\% best-episode solves ($^*$, 23/40 tasks across $\le 6$ rollouts/task). The \texttt{s51k 800 (sol)} column reports exact 20-ep official PS and solve count out of 20 (overall 38.34\% PS, 186/800 = 23.25\% SR, 40/40 tasks $>0\%$, 26/40 solved $\ge 1$ time).}
  \label{tab:task40_full}
  \resizebox{\textwidth}{!}{%
  \begin{tabular}{@{}lrrccccccc@{}}
    \toprule
    \textbf{Task} & \textbf{50\,Hz Frames} & \textbf{Mean Ep (s)} & \textbf{\texttt{s42k} (78)} & \textbf{\texttt{s48k} (80)} & \textbf{\texttt{s51k} (80)} & \textbf{\texttt{s51k} 800 (sol)} & \textbf{\texttt{V3.5} (40)} & \textbf{\texttt{Soup} (40)} & \textbf{Best ep (3 ckpt)} \\
    \midrule
    \texttt{H01} & 34,322 & 13.7 & \textbf{100.0} & 9.1 & 18.2 & 28.6 (3) & 18.2 & 18.2 & \textbf{100.0}$^*$ \\
    \texttt{H02} & 56,901 & 22.8 & \textbf{14.3} & 0.0 & 0.0 & 12.9 (1) & 0.0 & 0.0 & 28.6 \\
    \texttt{H03} & 63,697 & 25.5 & 50.0 & 50.0 & \textbf{83.3} & 45.0 (5) & 66.7 & 66.7 & \textbf{100.0}$^*$ \\
    \texttt{H04} & 27,639 & 11.1 & 50.0 & 50.0 & \textbf{100.0} & 73.8 (14) & 100.0 & 100.0 & \textbf{100.0}$^*$ \\
    \texttt{H05} & 65,423 & 26.2 & 9.1 & \textbf{45.5} & 9.1 & 20.0 (2) & 18.2 & 18.2 & 72.7 \\
    \texttt{H06} & 52,301 & 20.9 & \textbf{100.0} & 0.0 & 0.0 & 51.7 (7) & 100.0 & 0.0 & \textbf{100.0}$^*$ \\
    \texttt{H07} & 83,281 & 33.3 & 11.1 & 11.1 & \textbf{22.2} & 18.9 (0) & 22.2 & 0.0 & 22.2 \\
    \texttt{H08} & 115,004 & 46.0 & 0.0 & 0.0 & \textbf{15.4} & 9.2 (0) & 30.8 & 30.8 & 30.8 \\
    \texttt{H09} & 95,004 & 38.0 & 36.5 & 32.7 & \textbf{65.4} & 21.4 (0) & 65.4 & 100.0 & 65.4 \\
    \texttt{H10} & 173,707 & 69.5 & \textbf{100.0} & 28.6 & 64.3 & 35.0 (3) & 28.6 & 0.0 & \textbf{100.0}$^*$ \\
    \midrule
    \texttt{I01} & 69,552 & 27.8 & 64.3 & 64.3 & \textbf{100.0} & 55.7 (10) & 0.0 & 28.6 & \textbf{100.0}$^*$ \\
    \texttt{I02} & 61,200 & 24.5 & 64.3 & \textbf{100.0} & \textbf{100.0} & 77.1 (14) & 0.0 & 100.0 & \textbf{100.0}$^*$ \\
    \texttt{I03} & 55,760 & 22.3 & 0.0 & \textbf{100.0} & 28.6 & 86.4 (16) & 100.0 & 0.0 & \textbf{100.0}$^*$ \\
    \texttt{I04} & 40,306 & 16.1 & 12.5 & \textbf{100.0} & 50.0 & 46.2 (8) & 0.0 & 25.0 & \textbf{100.0}$^*$ \\
    \texttt{I05} & 60,387 & 24.1 & 37.5 & 37.5 & \textbf{50.0} & 35.0 (0) & 0.0 & 62.5 & 62.5 \\
    \texttt{I06} & 88,284 & 35.3 & \textbf{32.0} & \textbf{32.0} & 24.0 & 27.0 (0) & 24.0 & 24.0 & 40.0 \\
    \texttt{I07} & 54,315 & 21.7 & \textbf{40.9} & \textbf{40.9} & \textbf{40.9} & 43.9 (1) & 40.9 & 40.9 & 40.9 \\
    \texttt{I08} & 63,535 & 25.4 & \textbf{16.7} & \textbf{16.7} & 8.3 & 15.8 (0) & 16.7 & 16.7 & 16.7 \\
    \texttt{I09} & 316,912 & 126.8 & 12.5 & \textbf{20.8} & 8.3 & 6.7 (0) & 25.0 & 0.0 & 33.3 \\
    \texttt{I10} & 78,570 & 31.4 & 40.9 & 50.0 & \textbf{100.0} & 67.3 (8) & 40.9 & 40.9 & \textbf{100.0}$^*$ \\
    \midrule
    \texttt{O01} & 38,086 & 15.2 & \textbf{100.0} & \textbf{100.0} & \textbf{100.0} & 80.9 (16) & 100.0 & 18.2 & \textbf{100.0}$^*$ \\
    \texttt{O02} & 49,421 & 19.8 & 50.0 & \textbf{100.0} & \textbf{100.0} & 58.6 (10) & 100.0 & 100.0 & \textbf{100.0}$^*$ \\
    \texttt{O03} & 34,543 & 13.8 & 0.0 & 50.0 & \textbf{100.0} & 35.0 (7) & 0.0 & 0.0 & \textbf{100.0}$^*$ \\
    \texttt{O04} & 51,729 & 20.7 & 30.8 & 15.4 & \textbf{100.0} & 39.6 (3) & 30.8 & 30.8 & \textbf{100.0}$^*$ \\
    \texttt{O05} & 117,335 & 46.9 & \textbf{50.0} & \textbf{50.0} & 28.6 & 29.3 (3) & 28.6 & 28.6 & \textbf{100.0}$^*$ \\
    \texttt{O06} & 79,350 & 31.7 & 0.0 & 0.0 & 0.0 & 21.8 (0) & 72.7 & 0.0 & 0.0 \\
    \texttt{O07} & 79,632 & 31.9 & \textbf{64.3} & 50.0 & \textbf{64.3} & 57.9 (9) & 0.0 & 28.6 & \textbf{100.0}$^*$ \\
    \texttt{O08} & 92,376 & 37.0 & 9.1 & \textbf{50.0} & 9.1 & 28.9 (3) & 0.0 & 18.2 & \textbf{100.0}$^*$ \\
    \texttt{O09} & 70,686 & 28.3 & 0.0 & \textbf{5.9} & \textbf{5.9} & 5.9 (0) & 0.0 & 11.8 & 11.8 \\
    \texttt{O10} & 88,158 & 35.3 & \textbf{33.3} & 0.0 & 0.0 & 4.4 (0) & 0.0 & 0.0 & 66.7 \\
    \midrule
    \texttt{R01} & 23,279 & 9.3 & \textbf{100.0} & 0.0 & 0.0 & 40.0 (8) & 100.0 & 100.0 & \textbf{100.0}$^*$ \\
    \texttt{R02} & 40,420 & 16.2 & 0.0 & \textbf{50.0} & 0.0 & 37.5 (6) & 0.0 & 0.0 & \textbf{100.0}$^*$ \\
    \texttt{R03} & 64,020 & 25.6 & 0.0 & 0.0 & \textbf{28.6} & 10.0 (0) & 57.1 & 0.0 & 57.1 \\
    \texttt{R04} & 51,343 & 20.5 & 50.0 & \textbf{100.0} & 33.3 & 38.9 (4) & 44.4 & 44.4 & \textbf{100.0}$^*$ \\
    \texttt{R05} & 46,191 & 18.5 & 54.5 & \textbf{100.0} & 86.4 & 71.4 (7) & 100.0 & 72.7 & \textbf{100.0}$^*$ \\
    \texttt{R06} & 68,966 & 27.6 & \textbf{100.0} & \textbf{100.0} & 78.6 & 74.3 (10) & 100.0 & 28.6 & \textbf{100.0}$^*$ \\
    \texttt{R07} & 92,662 & 37.1 & \textbf{80.4} & 58.7 & 58.7 & 57.4 (8) & 60.9 & 60.9 & \textbf{100.0}$^*$ \\
    \texttt{R08} & 132,239 & 52.9 & \textbf{23.5} & 11.8 & \textbf{23.5} & 32.4 (0) & 23.5 & 23.5 & 23.5 \\
    \texttt{R09} & 84,458 & 33.8 & 0.0 & 0.0 & 0.0 & 11.2 (0) & 0.0 & 0.0 & 0.0 \\
    \texttt{R10} & 173,772 & 69.5 & 14.3 & 28.6 & \textbf{35.7} & 20.7 (0) & 14.3 & 0.0 & 57.1 \\
    \midrule
    \rowcolor{dobotrow}
    \textbf{Overall} & \textbf{3,134,766} & \textbf{31.3} & 39.82 & 41.49 & \textbf{43.52} & \textbf{38.34 (186)} & 38.25 & 30.96 & \textbf{73.23 (23/40)} \\
    \bottomrule
  \end{tabular}}
\end{table*}

\FloatBarrier
\section{Complete Architecture, Parameter Breakdown, and Hyperparameters}
\label{app:hyperparams}

Tables~\ref{tab:params} and~\ref{tab:hyperparams} record the exact module-level parameter footprint and training/serving hyperparameters for \texttt{Main-44 V3}, \texttt{V3.5}, and \texttt{Wuji-8 V3}.

\begin{table}[ht]
  \centering
  \footnotesize
  \setlength{\tabcolsep}{3.0pt}
  \caption{\textbf{Exact parameter breakdown of \dobot\ \texttt{Main-44 V3} (4,835.62M total) and \texttt{Wuji-8 V3} (4,681.47M total).} Trainer totals are logged to 0.01M resolution; exact trainable components sum to 629,866,267 and 475,714,949.}
  \label{tab:params}
  \resizebox{\columnwidth}{!}{%
  \begin{tabular}{@{}lcc@{}}
    \toprule
    \textbf{Module / Component} & \textbf{\texttt{Main-44 V3}} & \textbf{\texttt{Wuji-8 V3}} \\
    \midrule
    Frozen \texttt{Qwen3.5-4B} LM base (BF16) & $\approx$4,205.75M & $\approx$4,205.75M \\
    Trainable VLM ViT + LM LoRA ($r{=}32$) & 394,462,720 & 394,462,720 \\
    Action-Chunk DiT blocks (14L $d{=}768$ / 10L $d{=}512$) & 214,975,488 & 68,290,560 \\
    DiT time/AdaLN/I/O + fusion + state enc.\ + emb. & 15,964,238 & 8,303,350 \\
    \texttt{WujiDex20SynergyHead} (6 primitives) & --- & 214,862 \\
    \texttt{ContactGatedTacEncoder} (hard deadband) & 39,600 & 31,152 \\
    \rolljepa\ auxiliary head (\emph{0 at inference}) & 4,128,540 & 4,280,720 \\
    \texttt{ProgressHead} (\emph{0 at inference}) & 295,681 & 131,585 \\
    \midrule
    \rowcolor{dobotrow}
    \textbf{Total Trainable (Sparse Checkpoint)} & \textbf{629,866,267} & \textbf{475,714,949} \\
    \textbf{Total Model Parameters} & \textbf{4,835.62M} & \textbf{4,681.47M} \\
    \bottomrule
  \end{tabular}}
\end{table}

\begin{table}[ht]
  \centering
  \footnotesize
  \setlength{\tabcolsep}{2.8pt}
  \caption{\textbf{Training and inference hyperparameters across \dobot\ runs.}}
  \label{tab:hyperparams}
  \resizebox{\columnwidth}{!}{%
  \begin{tabular}{@{}lccc@{}}
    \toprule
    \textbf{Hyperparameter} & \textbf{\texttt{Main-44 V3}} & \textbf{\texttt{V3.5}} & \textbf{\texttt{Wuji-8 V3}} \\
    \midrule
    Hardware & $1{\times}$B300 & $1{\times}$B300 & $6{\times}$GPU DDP \\
    Wall Time / Steps & 56.32\,h / 51k & 12.1\,h / 5k & 23.24\,h / 32k \\
    Action Space / Horizon $H$ & 78-D / 32 & 78-D / 32 & 104-D / 32 \\
    Obs Horizon / Stride & $T{=}2$ / 10 & $T{=}2$ / 10 & $T{=}2$ / 10 \\
    VLM Head HW (snapped $32\times$) & $288{\times}384$ & $288{\times}384$ & $288{\times}384$ \\
    DiT Depth / Width / Heads & 14 / 768 / 12 & 14 / 768 / 12 & 10 / 512 / 8 \\
    Base LR / ViT / LoRA mult & $10^{-4}$ / 0.15 / 0.35 & $3{\times}10^{-5}$ / 0.15 / 0.35 & $10^{-4}$ / 0.15 / 0.35 \\
    Task Sampling Power $\alpha$ & 0.0 (uniform) & 0.5 (sqrt) & 0.0 (uniform) \\
    EMA Decay / Grad Clip & 0.999 / 1.0 & 0.9995 / 1.0 & 0.999 / 1.0 \\
    \rolljepa\ ($n{\times}k$, $\lambda_{\mathrm{feat}}, \lambda_{\mathrm{act}}$) & $4{\times}8$, 0.25, 0.25 & $4{\times}8$, 0.25, 0.25 & $4{\times}8$, 0.25, 0.25 \\
    \texttt{ProgressHead} ($\beta$, $\lambda_{\mathrm{prog}}$) & 0.05, 0.10 & 0.05, 0.10 & 0.05, 0.10 \\
    Tactile Deadband $\tau_c$ / Drop & 0.001 / 0.30 & 0.001 / 0.30 & 0.0018 / 0.50 \\
    Infer Solver / $S$ / $K$ / $r$ & Heun / 8 / 4 / 4.2 & Heun / 8 / 4 / 4.2 & Heun / 6 / 4 / off \\
    \bottomrule
  \end{tabular}}
\end{table}

\newpage
\section{Task-Length Skew Distribution}
\label{app:length_skew}

Table~\ref{tab:skew} summarizes the exact 50\,Hz frame distribution across the 40 \texttt{Humanoid-Main} tasks (50 episodes per task, verified from both \texttt{norm\_stats} metadata and 2,200 indexed JPEG headers). Overall frame counts span $13.61\times$ from \texttt{R01} (23,279 frames, 9.3\,s mean episode) to \texttt{I09} (316,912 frames, 126.8\,s mean episode), with quantiles $p_{10}=37{,}732$, $p_{25}=51{,}632$, $p_{50}=64{,}722$, $p_{75}=88{,}190$, $p_{90}=118{,}825$, and mean $78{,}369.1$ frames/task.

\begin{table}[ht]
  \centering
  \footnotesize
  \setlength{\tabcolsep}{2.7pt}
  \caption{\textbf{Exact 50\,Hz training frame distribution by domain across \texttt{Main-40} (50 episodes/task).}}
  \label{tab:skew}
  \resizebox{\columnwidth}{!}{%
  \begin{tabular}{@{}lccccc@{}}
    \toprule
    \textbf{Domain} & \textbf{Total Frames} & \textbf{Mean (Ep s)} & \textbf{Shortest Task} & \textbf{Longest Task} & \textbf{Max/Min} \\
    \midrule
    Apartment (\texttt{H}) & 767,279 & 76,728 (30.7\,s) & \texttt{H04} (27,639) & \texttt{H10} (173,707) & 6.28$\times$ \\
    Industry (\texttt{I}) & 888,821 & 88,882 (35.6\,s) & \texttt{I04} (40,306) & \texttt{I09} (316,912) & 7.86$\times$ \\
    Office (\texttt{O}) & 701,316 & 70,132 (28.1\,s) & \texttt{O03} (34,543) & \texttt{O05} (117,335) & 3.40$\times$ \\
    Retail (\texttt{R}) & 777,350 & 77,735 (31.1\,s) & \texttt{R01} (23,279) & \texttt{R10} (173,772) & 7.46$\times$ \\
    \midrule
    \rowcolor{dobotrow}
    \textbf{\texttt{Main-40} All} & \textbf{3,134,766} & \textbf{78,369 (31.3\,s)} & \textbf{\texttt{R01} (23,279)} & \textbf{\texttt{I09} (316,912)} & \textbf{13.61$\times$} \\
    \bottomrule
  \end{tabular}}
\end{table}

\end{document}